\documentclass{sbc2023}%

\usepackage{graphicx}
\usepackage[utf8]{inputenc}
\usepackage[misc,geometry]{ifsym} 
\usepackage{fontspec}
\usepackage{academicons}
\usepackage{color}
\usepackage{hyperref} 
\usepackage{aas_macros}
\usepackage[bottom]{footmisc}
\usepackage{supertabular}
\usepackage{afterpage}
\usepackage{url}
\usepackage{pifont}
\usepackage{multicol}
\usepackage{multirow}
\usepackage{booktabs}
\usepackage{listings}

\setcitestyle{square}

\definecolor{orcidlogo}{rgb}{0.37,0.48,0.13}
\definecolor{unilogo}{rgb}{0.16, 0.26, 0.58}
\definecolor{maillogo}{rgb}{0.58, 0.16, 0.26}
\definecolor{darkblue}{rgb}{0.0,0.0,0.0}
\hypersetup{colorlinks,breaklinks,
            linkcolor=darkblue,urlcolor=darkblue,
            anchorcolor=darkblue,citecolor=darkblue}

\copyrightstatement{This work is licensed under a Creative Commons Attribution 4.0 International License}

\title{DEBISS-eval: Expert-Annotated Assessment of Brazilian Portuguese Debate Data for LLM Evaluation}

\author[Souza et al. 2026]{
\affil{\textbf{Klaywert Souza}~\href{https://orcid.org/0009-0006-6235-0657}{\textcolor{orcidlogo}{\aiOrcid}}~~[~\textbf{Federal University of Campina Grande}~|\href{mailto:klaywertdanillo@copin.ufcg.edu.br}{~\textbf{\textit{klaywertdanillo@copin.ufcg.edu.br}}}~]}

\affil{\textbf{Cláudio Campelo}~\href{https://orcid.org/0000-0003-4404-2344}{\textcolor{orcidlogo}{\aiOrcid}}~~[~\textbf{Federal University of Campina Grande}~|\href{mailto:campelo@computacao.ufcg.edu.br}{~\textbf{\textit{campelo@computacao.ufcg.edu.br}}}~]}

}

\begin{document}

\begin{frontmatter}
\maketitle

\begin{mail}
Universidade Federal de Campina Grande, Av. Aprígio Veloso, 882, Universitário, Campina Grande, PB, 58429-900, Brazil.
\end{mail}


\begin{abstract}
\textbf{Abstract}
\noindent This study addresses the automated assessment of
debater performance in Brazilian Portuguese, focusing
on semi-structured academic debate transcriptions. It
proposes an expert-annotated benchmark and an
experimental setup to evaluate the effectiveness of
Large Language Models (LLMs) in debate assessment
tasks. The research tackles key challenges in the
field, including the scarcity of evaluation benchmarks
for spoken debate data, the absence of
expert-annotated resources for languages other than
English, and the limited empirical evidence on the
reliability of LLMs as evaluators of argumentation
quality. Aiming to bridge these gaps, particularly in
the underrepresented Brazilian Portuguese context,
this work introduces \textbf{DEBISS-eval}, an
expert-annotated benchmark built upon the existing
DEBISS corpus of 16 semi-structured classroom debates.
Five independent expert judges with backgrounds in
Linguistics evaluated each debater across nine
criteria, including argumentation, coherence,
persuasion, engagement, and adaptability, achieving
moderate to good inter-annotator agreement
(ICC(2,k)~$= 0.806$, ICC(3,k)~$= 0.915$). Using this
benchmark, we evaluate three commercial LLMs (GPT-4o,
Gemini 2.5 Flash, and Claude Opus) across four
instruction configurations ranging from unconstrained
to rubric-based, with each condition repeated three
times to assess output stability, yielding 576
individual API calls. Results show that the best
configurations achieve Winners Accuracy of $0.69$ and
rank correlations up to $\rho = 0.74$ against expert
consensus rankings, with LLM assessments showing
higher alignment with participant self-evaluations
than with expert judgments. Instruction design showed a more pronounced effect on assessment quality than model selection in this study,
with the contrast between event-based and rubric-based
approaches yielding the only statistically significant
differences observed. Notably, intra-run
consistency analysis revealed that commercial LLM APIs
do not produce fully deterministic outputs even at
zero temperature (mean intra-run $\tau = 0.83$). These
findings underscore the potential of LLMs as auxiliary
tools for debate assessment while highlighting the
importance of instruction design and the need for
continued development of evaluation resources for
languages beyond English.
\end{abstract}



\end{frontmatter}

\section{Introduction}
\label{sec:intro}

Argumentation is widely recognized as a fundamental skill in
academic and professional contexts, playing a central role in
the development of critical thinking, reasoning, and effective
communication \citep{kuhn2005education, Andrews03102019}.
Among the various pedagogical strategies employed to cultivate
these competencies, academic debates stand out as particularly
effective, as they require participants to construct and defend
arguments, respond to counterarguments, and adapt their discourse
in real time \citep{ericson2011debater}. In educational settings,
debates are frequently used to assess students' ability to
articulate ideas, engage with opposing viewpoints, and
demonstrate mastery of a given topic
\citep{Jagger01022013}. However, evaluating debate
performance remains a significant challenge: it is inherently
subjective, demands considerable time from trained evaluators,
and is difficult to scale across large cohorts of students
\citep{10.1162/COLIa00295}.

The assessment of debate performance in educational contexts
typically involves multiple evaluative perspectives. Expert or
instructor evaluation, based on predefined criteria, represents
the most common approach \citep{ericson2011debater}.
Self-assessment, in which participants reflect on their own
performance, is widely used for promoting metacognitive awareness
\citep{Boud01092013}. Peer assessment, whereby participants
evaluate one another, offers yet another perspective
\citep{doi:10.3102/00346543068003249}. Each source captures
different facets of debate quality, and establishing reliable,
well-documented expert consensus from expert evaluations is a
critical prerequisite for any attempt to automate the assessment
process. Yet, expertly annotated benchmarks for debate assessment
remain scarce, particularly for semi-structured debate formats
and for languages other than English.

The rapid advancement of Large Language Models (LLMs) has
opened new possibilities for automating complex evaluation
tasks that were previously reserved for human experts. The
so-called \textit{LLM-as-a-judge} paradigm, in which LLMs are
employed to assess the quality of texts, responses, or
interactions, has gained considerable traction in recent years
\citep{NEURIPS2023_91f18a12, gu2026survey,
li2024llmsasjudgescomprehensivesurveyllmbased}. This paradigm
has been successfully applied to a variety of domains, including
essay scoring \citep{MIZUMOTO2023100050}, code review
\citep{zhuo-2024-ice}, and summarization evaluation
\citep{liu-etal-2023-g}, often achieving levels of agreement
with human judgments that are comparable to inter-annotator
agreement among humans themselves. More recent work has
investigated the reliability and potential biases of LLM
evaluators, including position bias, verbosity bias, and
self-preference bias \citep{wang-etal-2024-large-language-models-fair,
10.1145/3654777.3676450}, contributing to a more nuanced
understanding of the strengths and limitations of this
approach.

Despite these advances, the application of LLMs to the
evaluation of \textit{debates} remains largely underexplored.
The few existing studies in this direction have focused
primarily on formal, highly structured debate formats in
English \citep{liang-etal-2024-debatrix,
zhang-etal-2016-conversational}, leaving a substantial gap in
the literature concerning semi-structured debates. Unlike
formal debates, which follow rigid turn-taking rules and
predefined roles, semi-structured debates, such as those
commonly employed in classroom settings, offer greater
flexibility and encourage more organic, exploratory
discussions \citep{cattani2003spatial}. This flexibility
introduces additional challenges for automated assessment, as
evaluators must account for spontaneous interactions, varying
levels of participation, and less predictable discourse
patterns. Furthermore, the vast majority of existing work on
automated argumentation assessment has been conducted
exclusively in English, resulting in a scarcity of resources,
benchmarks, and empirical evidence for other languages.
Brazilian Portuguese, in particular, remains virtually
uncharted territory in this domain, despite the widespread use
of debates as a pedagogical tool in Brazilian universities
and schools.

In this paper, we address these gaps through two main
contributions. First, we introduce \textbf{DEBISS-eval}, an
expert-annotated benchmark for the assessment of
semi-structured academic debates in Brazilian Portuguese.
DEBISS-eval is built upon the existing DEBISS corpus
\citep{souza2025debiss}, a collection of 16 transcribed
classroom debates conducted at the Federal University of
Campina Grande, Brazil. We extend this corpus with quality
assessments provided by five independent expert judges with
backgrounds in Linguistics, who evaluated each debater
across nine criteria: Organization and Clarity, Use of
Examples, Argumentation, Coherence, Persuasion, Engagement,
Adaptability, Preparation, and Mastery of the Topic. The
annotation process was designed to ensure reliability,
achieving moderate to good inter-annotator agreement
(ICC(2,k)~$= 0.806$). To the best of our knowledge,
DEBISS-eval is the first publicly available benchmark
specifically designed for the assessment of semi-structured
debates in Brazilian Portuguese.

Second, we conduct an empirical study leveraging the proposed
benchmark to evaluate the extent to which commercial LLMs can
approximate the expert judgments established in DEBISS-eval.
Specifically, we evaluate three widely used models (GPT-4o,
Gemini 2.5 Flash, and Claude Opus) on their ability to
produce debater rankings that align with those derived from
expert annotations and from participants' self-assessments.
Additionally, we examine the sensitivity of LLM assessments
to variations in instruction design by employing four
evaluation configurations that differ in their level of
structure, ranging from fully unconstrained (where the model
freely determines evaluation criteria) to highly structured
(where detailed rubrics and scoring mechanisms are provided).
To ensure robustness, each experimental condition was repeated
three times, yielding 576 individual API calls.

More specifically, this work is guided by the following
research questions:

\begin{itemize}
    \item \textbf{RQ1:} How reliable are expert human
    judgments when assessing semi-structured academic
    debates in Brazilian Portuguese, and what patterns of
    agreement and disagreement emerge across evaluation
    criteria?

    \item \textbf{RQ2:} To what extent can commercial LLMs
    approximate the expert assessments established in
    DEBISS-eval, and how do these automated assessments
    compare against participants' self-evaluations?

    \item \textbf{RQ3:} How sensitive are LLM assessment
    outcomes to variations in instruction design and model
    selection?
\end{itemize}

The remainder of this paper is organized as follows.
Section~\ref{sec:related} reviews related work on automated
argumentation assessment and the \textit{LLM-as-a-judge}
paradigm. Section~\ref{sec:benchmark} presents the DEBISS-eval
benchmark, including the corpus, the expert annotation process,
and the self-assessment data. Section~\ref{sec:methodology}
describes the experimental methodology, covering models,
instruction design, and evaluation metrics.
Section~\ref{sec:results} reports the experimental results.
Section~\ref{sec:discussion} discusses the findings, practical
implications, and limitations of the study. Finally,
Section~\ref{sec:conclusion} concludes the paper and outlines
directions for future work.

\section{Related Work}
\label{sec:related}

This section reviews the literature across three areas relevant
to this study: computational argumentation and debate
assessment, the use of LLMs as evaluators, and semi-structured
debates in educational contexts.

\subsection{Computational Argumentation and Debate Assessment}

The computational analysis of argumentation has a rich history
within Natural Language Processing (NLP). Early work focused on
argument mining, i.e., the automatic identification and
classification of argumentative structures in text.
\citet{10.1145/1568234.1568246} investigated argumentation
mining in legal documents, addressing the detection,
classification, and structural analysis of arguments, while
\citet{SchaeferStede+2021+45+58} surveyed argument mining
techniques applied to social media platforms such as Twitter.
These efforts laid the groundwork for understanding how
arguments are structured and expressed across different genres,
though they primarily address the \textit{structural} dimension
of argumentation rather than providing holistic assessments of
argumentative \textit{quality}.

A growing body of work has focused specifically on debates as
a domain for computational analysis. \citet{slonim2021autonomous}
presented Project Debater, an autonomous debating system
developed by IBM capable of engaging in live debates with
humans, representing a milestone in the integration of argument
mining, stance detection, and natural language generation for
argumentation. In the context of debate evaluation,
\citet{zhang-etal-2016-conversational} investigated the
prediction of audience persuasion in Oxford-style debates using
conversational flow features, demonstrating that the dynamics
of interaction between debaters carry significant predictive
power beyond the content of individual arguments alone.

Several debate corpora have been developed to support
computational argumentation research. \citet{ruiz-dolz-sanchez-2023-vivesdebate}
introduced VivesDebate, a large, richly annotated corpus of
professional debate transcripts in Catalan, subsequently
translated into Spanish and English, featuring annotations for
argumentative propositions, relations, and professional
evaluations. This corpus was later extended with
VivesDebate-Speech \citep{ruiz-dolz-etal-2023-automatic},
incorporating audio features for multimodal argument mining.
\citet{mestre-etal-2021-arg} presented M-Arg, a multimodal
dataset of US presidential debates annotated for argument
mining through crowdsourcing, comprising 7 hours of audio with
over 6,500 utterances. \citet{pougue2021debagreement}
contributed DEBAGREEMENT, a dataset focused on agreement and
disagreement detection in online debates. Table~\ref{tab:corpora_comparison}
provides a comparative overview of these resources alongside
the DEBISS corpus used in this study.

\begin{table*}[t]
\centering
\caption{Comparison of debate corpora. DEBISS is the only
resource combining semi-structured format, spoken modality,
Brazilian Portuguese, and participant self-assessments.}
\label{tab:corpora_comparison}
\begin{tabular}{lcccccc}
\toprule
\textbf{Corpus} & \textbf{Language} & \textbf{Format} &
\textbf{Modality} & \textbf{Debates} & \textbf{Duration} &
\textbf{Evaluation} \\
\midrule
VivesDebate & CA/ES/EN & Formal & Text & 29 & N/A &
Professional \\
VivesDebate-Speech & CA/ES/EN & Formal & Audio+Text & 29 &
$\sim$45h & Professional \\
M-Arg & EN & Formal & Audio+Text & 3 & 7h & Crowdsourced \\
DEBAGREEMENT & EN & Online & Text & N/A & N/A &
User votes \\
PanelBench & EN & Formal & Text & 50 & N/A &
Competition \\
\textbf{DEBISS} & \textbf{PT-BR} & \textbf{Semi-struct.} &
\textbf{Audio+Text} & \textbf{16} & \textbf{9h37min} &
\textbf{Self+Expert} \\
\bottomrule
\end{tabular}
\end{table*}

More recently, \citet{liang-etal-2024-debatrix} introduced
Debatrix, a benchmark and evaluation framework for assessing
the quality of competitive, formal debates using LLMs.
Debatrix features a vertical, iterative chronological analysis
and a horizontal, multi-dimensional evaluation collaboration,
along with the PanelBench benchmark for comparing system
performance against actual debate outcomes. Their results
demonstrated notable improvements over directly using LLMs for
debate evaluation. However, Debatrix focuses exclusively on
formal debate formats in English, where rigid turn-taking rules
and predefined speaking roles impose a high degree of structure
on the discourse. This leaves open the question of whether
similar approaches can be effective in less structured, more
spontaneous debate settings conducted in other languages.

As shown in Table~\ref{tab:corpora_comparison}, the existing
landscape of debate corpora reveals two notable gaps. First,
none of the available resources targets semi-structured debates,
which are the predominant format used in educational contexts.
Second, Brazilian Portuguese is entirely absent from existing
debate evaluation resources. The DEBISS corpus
\citep{souza2025debiss} and the DEBISS-eval benchmark
introduced in this paper address both of these gaps
simultaneously.

\subsection{LLMs as Evaluators}

The use of Large Language Models as automated evaluators has
emerged as a prominent research direction, commonly referred
to as the \textit{LLM-as-a-judge} paradigm. This approach
gained significant momentum following the work of
\citet{NEURIPS2023_91f18a12}, who proposed MT-Bench and the
Chatbot Arena as frameworks for evaluating conversational AI
systems using LLM judges. Their findings demonstrated that
strong LLMs such as GPT-4 could achieve high agreement with
human preferences, approaching the level of agreement observed
among human annotators themselves.

Since then, the \textit{LLM-as-a-judge} paradigm has been
applied across a wide range of evaluation tasks. In text
summarization, \citet{liu-etal-2023-g} proposed G-Eval, a
framework that uses chain-of-thought prompting to guide LLMs
through multi-dimensional evaluation of generated summaries,
achieving strong correlations with human judgments. In the
domain of argumentation, recent work has investigated LLMs'
capacity to assess the persuasiveness of arguments.
\citet{pauli-etal-2025-measuring, rescala-etal-2024-language} examined LLMs' performance
in detecting convincing arguments, demonstrating that
combining predictions from different LLMs yields significant
performance gains that can surpass human performance. These
findings suggest that LLMs possess a sophisticated
understanding of argumentative quality, though the extent to
which this generalizes to multi-party, spoken debates remains
an open question.

A growing body of work has investigated the reliability,
biases, and limitations of LLM evaluators.
\citet{stureborg2024largelanguagemodelsinconsistent} demonstrated that LLMs exhibit
significant inconsistencies when used as evaluators, producing
different scores for the same input across repeated
evaluations. Position bias, whereby the order in which
candidates are presented influences the assigned scores, has
been documented as a systematic concern
\citep{wang-etal-2024-large-language-models-fair}. Additional
biases include verbosity bias, which causes models to favor
longer responses, self-preference bias, which leads models to
favor outputs generated by the same model family, and
anchoring effects \cite{shankar2024validates}. These findings
underscore the importance of carefully designed evaluation
protocols and the need for empirical validation of LLM
judgments against human expert consensus, which constitutes a
central goal of the present study.

The vast majority of work on LLM-based evaluation has been
conducted in English, and the extent to which these findings
generalize to other languages remains an open question. This
gap is particularly relevant for languages like Brazilian
Portuguese, which, despite being one of the most widely spoken
languages in the world, remains underrepresented in NLP
evaluation benchmarks. The present study contributes to
closing this gap by providing the first empirical assessment of
LLMs as judges of debate quality in Brazilian Portuguese.

\subsection{Semi-Structured Debates in Educational Contexts}

Academic debates have long been recognized as effective
pedagogical tools for developing critical thinking,
argumentation skills, and content mastery across a variety of
disciplines \citep{Jagger01022013, Koklanaris14072008}. In the
educational literature, debates are valued not only for their
capacity to promote deep engagement with subject matter but
also for fostering skills in active listening, perspective
taking, and oral communication \citep{ericson2011debater}.

A key distinction in the debate literature is between
\textit{formal} (or competitive) and \textit{semi-structured}
(or classroom) debate formats \citep{cattani2003spatial}.
Formal debates follow strict rules governing turn-taking,
speaking times, and participant roles (e.g., proposition
versus opposition), as seen in formats such as British
Parliamentary or Lincoln-Douglas. Semi-structured debates, by
contrast, are designed for pedagogical rather than competitive
purposes and allow for greater flexibility in how participants
engage with one another. In these settings, turn-taking is
more fluid, participants may intervene spontaneously, and the
discourse tends to be more exploratory and less adversarial
\citep{souza2025debiss}. While this flexibility promotes
broader participation and more authentic discussion, it also
makes evaluation considerably more challenging, as the
criteria for quality become more context-dependent and less
amenable to standardized rubrics.

The DEBISS corpus \citep{souza2025debiss}, which serves as the foundation for our benchmark, exemplifies this semi-structured format. It comprises transcriptions of debates conducted among first-semester computer science undergraduates at the Federal University of Campina Grande on the theme ``Generative Artificial Intelligence and its Impacts on Society''. The specific demographic of the participants—university novices with a foundational technical interest—influenced the debate style, which frequently combined spontaneous, common-sense reasoning with emerging technical terminology. Crucially, DEBISS also includes participant self-assessments, combining spoken debate data with evaluation metadata in Portuguese. Table~\ref{tab:debissstats} provides a statistical summary of the corpus.

\begin{table}[h!]
\centering
\caption{DEBISS stats numbers}
\begin{tabular}{@{}ll@{}}
\toprule
\multicolumn{1}{c}{\textbf{Metric}} & \multicolumn{1}{c}{\textbf{Value}} \\ \midrule
Number of debaters & 67 \\
Number of groups & 16 \\
Total audio length of recordings & 9 hours and 37 minutes \\
Number of tokens & 130697 \\
Words lexical diversity\footnotemark & 0.062 \\
\bottomrule
\end{tabular}
\label{tab:debissstats}
\end{table}

\footnotetext{Measure of vocabulary variation within a text}

The assessment of debate performance in educational contexts
typically involves multiple evaluative perspectives. Expert or
instructor evaluation, based on predefined criteria such as
argumentation quality, organization, and adaptability,
represents the most common approach
\citep{ericson2011debater}. Self-assessment, in which
participants reflect on their own performance, is also widely
used as a tool for promoting metacognitive awareness and
self-regulated learning \citep{Boud01092013}. Peer
assessment, whereby participants evaluate one another, offers
yet another perspective that can complement expert judgments
\citep{doi:10.3102/00346543068003249}. Each of these evaluation sources
captures different facets of debate quality, and prior
research has shown that correlations among them are often
moderate at best, reflecting genuine differences in evaluative
perspective rather than mere measurement error
\citep{falchikov2013improving}. The present work extends
DEBISS with expert annotations and uses the resulting
benchmark, DEBISS-eval, to evaluate the feasibility of
automated assessment using LLMs, thereby connecting the
educational debate literature with recent advances in NLP and
artificial intelligence.

\section{The DEBISS-eval Benchmark}
\label{sec:benchmark}

This section describes the construction of DEBISS-eval, an
expert-annotated benchmark for the automated assessment of
semi-structured academic debates in Brazilian Portuguese. We
first present the underlying DEBISS corpus
(Section~\ref{subsec:corpus}), then describe the participant
self-assessment data (Section~\ref{subsec:selfassessment}),
the expert annotation process
(Section~\ref{subsec:expertannotation}), and finally discuss
data availability (Section~\ref{subsec:availability}).

\subsection{The DEBISS Corpus}
\label{subsec:corpus}

The DEBISS (Individual, Semi-structured and Spoken Debates)
corpus \citep{souza2025debiss} is a collection of
semi-structured academic debates conducted in Brazilian
Portuguese. The corpus was compiled from classroom debates
involving 67 first-semester undergraduate students enrolled in
Computer Science courses at the Federal University of Campina
Grande (UFCG), Brazil. Participants were organized into 16
groups, each comprising 3 to 5 debaters, and all debates
revolved around the theme ``Generative Artificial Intelligence
and its Impacts on Society''.

\begin{figure}[h!]
\centering
\includegraphics[width=0.5\linewidth]{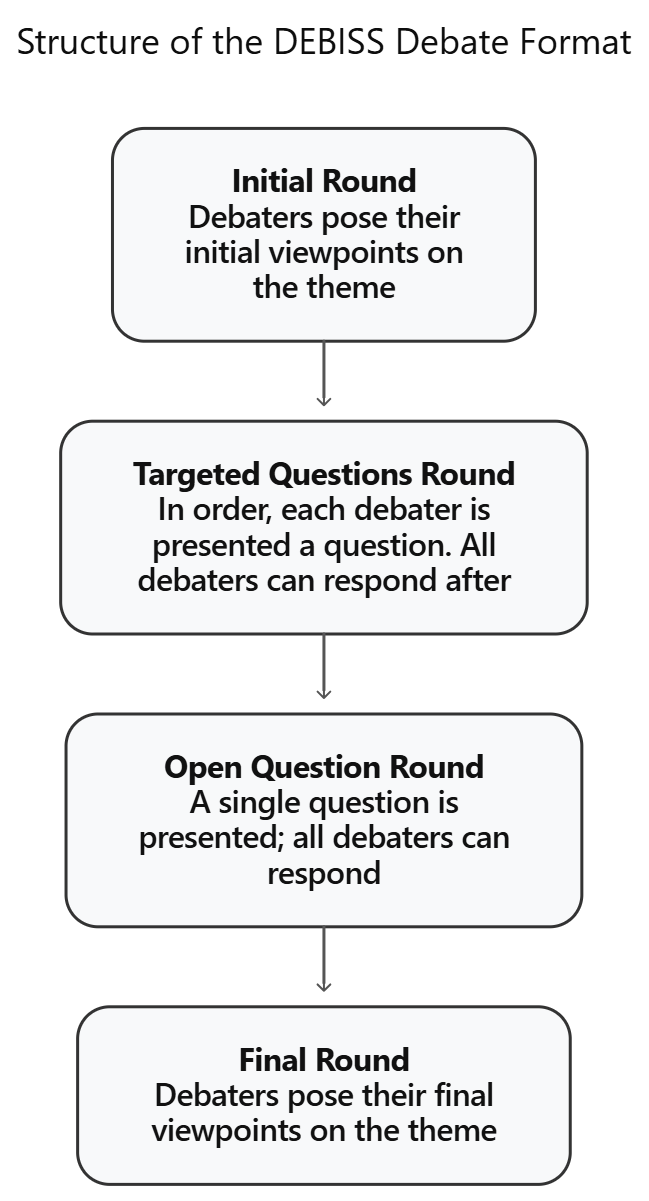}
\caption{Overview of the DEBISS corpus data format.}
\label{fig:debiss-format}
\end{figure}

Each debate followed a semi-structured format that integrates
pre-defined questions posed by a moderator with periods of
open-ended discussion, empowering participants to articulate
their perspectives, issue responses, and formulate
counter-arguments. This format reflects authentic
classroom practice, where the goal is pedagogical rather than
competitive: students are encouraged to explore ideas, engage
with differing viewpoints, and develop their argumentation
skills in a supportive environment. The structure and steps 
of the DEBISS Debate format are illustrated in Figure~\ref{fig:debiss-format}.

The resulting dataset contains 9 hours and 37 minutes of
recorded audio, fully transcribed and structured in CSV format
with speaker identification and timestamps.
Table~\ref{tab:corpus_stats} summarizes the key statistics of
the corpus.

\begin{table}[t]
\centering
\caption{Descriptive statistics of the DEBISS corpus. Values
are reported per debate.}
\label{tab:corpus_stats}
\begin{tabular}{lrrrr}
\toprule
\textbf{Measure} & \textbf{Mean} & \textbf{SD} &
\textbf{Min} & \textbf{Max} \\
\midrule
Participants     & 3.94  & 0.75  & 3   & 5   \\
Duration (min)   & 33.82 & 10.45 & 18  & 55  \\
Tokens           & 5,892 & 2,103 & 2,841 & 10,247 \\
Unique words     & 1,247 & 398   & 712 & 2,089 \\
Lexical diversity& 0.21  & 0.04  & 0.15 & 0.31 \\
\bottomrule
\end{tabular}
\end{table}

The specific demographic profile of the participants,
namely university novices with a foundational technical
interest, had a considerable influence on the style of the
debates: their argumentation was frequently more spontaneous
and less formally organized, combining common-sense reasoning
with emerging technical terminology. This characteristic makes
the corpus particularly relevant for studying automated
assessment in realistic educational settings, where debaters
exhibit varying levels of argumentative sophistication. Figure~\ref{fig:debate_excerpt} 
illustrates a representative excerpt from one of the debates in the corpus, accompanied by
an English translation.

\begin{figure}[t]
\centering
\fbox{\parbox{0.95\columnwidth}{
\small
\textbf{Moderator:} Qual o impacto da inteligência artificial
generativa na educação? \\
\textit{[What is the impact of generative artificial
intelligence on education?]} \\[4pt]
\textbf{Debater 1:} Eu acho que a IA generativa pode ser uma
ferramenta muito útil, mas o problema é que muitos alunos
estão usando ela pra fazer trabalhos sem realmente aprender o
conteúdo. \\
\textit{[I think generative AI can be a very useful tool, but
the problem is that many students are using it to complete
assignments without actually learning the content.]} \\[4pt]
\textbf{Debater 3:} Concordo com o que ele disse, mas acho
que a gente também tem que pensar no papel do professor. Se o
professor muda a forma de avaliar, esse problema diminui. \\
\textit{[I agree with what he said, but I think we also need
to consider the teacher's role. If the teacher changes the
assessment approach, this problem decreases.]}
}}
\caption{Illustrative excerpt from a DEBISS debate with
English translation. The semi-structured format allows
spontaneous interaction and cross-referencing between
participants.}
\label{fig:debate_excerpt}
\end{figure}

\subsection{Participant Self-Assessments}
\label{subsec:selfassessment}

As part of the original DEBISS data collection protocol, all
debate participants completed a self-assessment questionnaire
following their respective debates. The questionnaire was
designed to capture participants' perceptions of their own
performance across multiple dimensions, including their
satisfaction with their arguments, their perceived ability to
respond to counterarguments, and their overall assessment of
their contribution to the discussion.

Responses were collected on a Likert-type scale, from which
an aggregate self-assessment score was derived for each
participant. These scores were subsequently converted into
within-group rankings, enabling direct comparison with expert
rankings and LLM-generated rankings. The conversion procedure
followed a standard competition ranking approach: if two
participants within the same group received identical
aggregate scores, both were assigned the same rank, and the
subsequent rank was incremented accordingly (e.g., if two
participants tied for rank 1, the next participant received
rank 3).

Self-assessment data was available for 14 of the 16 debates
used in this study. Groups 4 and 15 were excluded from the
self-assessment analysis due to incomplete questionnaire
responses.

\subsection{Expert Annotation}
\label{subsec:expertannotation}

To establish a reliable expert consensus for debate quality
assessment, we recruited five expert judges to independently
evaluate all debaters across the 16 debates. This section
describes the judge selection process, the evaluation
criteria, the annotation procedure, and the resulting
inter-annotator agreement.

\subsubsection{Judge Selection and Qualifications}

The five judges were selected based on their academic
background and relevant expertise. All judges held degrees in
Linguistics with a specialization in Brazilian Portuguese and
possessed prior experience with the analysis of spoken
discourse and the debate genre. This profile was chosen to
ensure that the evaluators could assess both the linguistic
quality and the argumentative substance of the debates with
appropriate disciplinary rigor.

\subsubsection{Evaluation Criteria}

The judges evaluated each debater on nine criteria adapted
from established debate assessment frameworks
\citep{ericson2011debater}. Each criterion was rated on a
five-point ordinal scale: Very poor, Poor, Fair, Good, and
Very good. The criteria are defined as follows:

\begin{enumerate}
    \item \textbf{Organization and Clarity:} Evaluates how
    effectively the debater structures their discourse,
    including the logical progression of ideas, the use of
    transitions, and the overall intelligibility of the
    presentation.
    
    \item \textbf{Use of Examples:} Assesses the debater's
    ability to support their arguments with relevant,
    well-chosen examples, whether drawn from personal
    experience, technical knowledge, or external sources.
    
    \item \textbf{Argumentation:} Evaluates the clarity,
    logical structure, and soundness of the arguments
    presented, including the ability to construct
    well-founded claims and provide supporting reasoning.
    
    \item \textbf{Coherence:} Measures the internal
    consistency of the debater's discourse, assessing
    whether their positions remain logically connected
    throughout the debate and whether successive
    contributions align with previously stated viewpoints.
    
    \item \textbf{Persuasion:} Assesses the debater's
    effectiveness in convincing others of their viewpoint
    through rhetorical strategies, strength of evidence,
    and the overall impact of their contributions on the
    discussion.
    
    \item \textbf{Engagement:} Evaluates the debater's
    level of active participation in the discussion,
    including their willingness to respond to questions,
    comment on other debaters' contributions, and
    contribute spontaneously beyond the minimum required
    interactions.
    
    \item \textbf{Adaptability:} Measures the debater's
    capacity to respond to unexpected arguments, questions,
    or shifts in the discussion, reflecting their ability
    to think critically and adjust their strategy in real
    time.
    
    \item \textbf{Preparation:} Assesses the level of prior
    preparation evident in the debater's contributions,
    including familiarity with the topic, the use of
    relevant examples, and the depth of their initial
    arguments.
    
    \item \textbf{Mastery of the Topic:} Evaluates the
    debater's demonstrated depth of knowledge regarding the
    subject matter, including their ability to discuss
    nuances, provide accurate information, and engage
    substantively with the topic beyond surface-level
    observations.
\end{enumerate}

In addition to the nine criteria, the evaluation form
included qualitative components. For each debate, judges
first provided a general impression describing the overall
quality and dynamics of the discussion. Then, for each
individual debater, judges wrote a detailed account of
specific moments or behaviors that stood out during their
performance. Finally, judges indicated which debater
they considered to have delivered the best overall
performance, along with a written justification for their
choice. Table~\ref{tab:criteria_scale} summarizes the
rating scale and its numerical encoding used for
quantitative analysis.

\begin{table}[t]
\centering
\caption{Rating scale used by expert judges for each of the
nine evaluation criteria, with the corresponding numerical
encoding adopted for quantitative analysis.}
\label{tab:criteria_scale}
\begin{tabular}{lc}
\toprule
\textbf{Label} & \textbf{Numerical Value} \\
\midrule
Very poor  & 1 \\
Poor       & 2 \\
Fair       & 3 \\
Good       & 4 \\
Very good  & 5 \\
\bottomrule
\end{tabular}
\end{table}

\subsubsection{Annotation Procedure}

Each judge independently listened to all 16 debate recordings
and read the corresponding transcriptions. Judges assigned a
5-point scale score for each of the nine criteria for every
debater. An overall score for each debater was computed as the
arithmetic mean of the nine criteria scores. These overall
scores were then converted into within-group rankings using
the same competition ranking procedure described in
Section~\ref{subsec:selfassessment}.

To produce a single consensus ranking per debate, the
individual judges' rankings were aggregated. For each debater,
a mean rank across the five judges was computed, and the final
consensus ranking was determined by ordering debaters within
each group according to their mean rank.

\subsubsection{Inter-Annotator Agreement}
\label{subsubsec:iaa}

To assess the reliability of the expert annotations, we
computed multiple agreement metrics, as summarized in
Table~\ref{tab:iaa_detailed}.

\begin{table*}[t]
\centering
\caption{Inter-annotator agreement among the five expert
judges, reported per evaluation criterion and overall
(mean score across all nine criteria). ICC(2,1): two-way
random, single measures, absolute agreement. ICC(2,k):
two-way random, average measures, absolute agreement.
ICC(3,k): two-way mixed, average measures, consistency.
$n$: number of rated debaters; $k = 5$ raters for all
criteria.}
\label{tab:iaa_detailed}
\begin{tabular}{lcccccc}
\toprule
\textbf{Criterion} & \textbf{ICC(2,1)} &
\textbf{ICC(2,k)} & \textbf{ICC(3,k)} &
\textbf{Kripp. $\alpha$} & \textbf{Spearman $\rho$} &
\textbf{Pearson $r$} \\
\midrule
Organization and Clarity & 0.313 & 0.695 & 0.809 &
0.262 & 0.473 & 0.467 \\
Use of Examples          & 0.403 & 0.772 & 0.845 &
0.361 & 0.522 & 0.534 \\
Argumentation            & 0.421 & 0.784 & 0.854 &
0.376 & 0.525 & 0.537 \\
Coherence                & 0.280 & 0.660 & 0.800 &
0.227 & 0.456 & 0.441 \\
Persuasion               & 0.452 & 0.805 & 0.864 &
0.421 & 0.559 & 0.563 \\
Engagement               & 0.476 & 0.819 & 0.892 &
0.441 & 0.627 & 0.627 \\
Adaptability             & 0.343 & 0.723 & 0.830 &
0.308 & 0.502 & 0.503 \\
Preparation              & 0.382 & 0.756 & 0.868 &
0.332 & 0.567 & 0.568 \\
Mastery of the Topic     & 0.362 & 0.739 & 0.871 &
0.291 & 0.575 & 0.573 \\
\midrule
\textbf{Overall}         & \textbf{0.454} &
\textbf{0.806} & \textbf{0.915} & \textbf{0.438} &
\textbf{0.716} & \textbf{0.692} \\
\bottomrule
\end{tabular}
\end{table*}

Table~\ref{tab:iaa_detailed} reports inter-annotator
agreement among the five expert judges across all nine
evaluation criteria. Overall, the judges achieved moderate
absolute agreement at the individual level (ICC(2,1) $=
0.454$) and good to excellent agreement when considering
the mean of all five raters (ICC(2,k) $= 0.806$; ICC(3,k)
$= 0.915$). Krippendorff's $\alpha = 0.438$ indicates
moderate agreement, which is consistent with the inherent
subjectivity of debate quality assessment
\citep{krippendorff2011computing}.

At the criterion level, Engagement exhibited the highest
agreement (ICC(2,1) $= 0.476$, $\alpha = 0.441$), likely
because participation levels are relatively straightforward
to observe. Coherence, by contrast, showed the lowest
agreement (ICC(2,1) $= 0.280$, $\alpha = 0.227$),
reflecting the more subjective nature of assessing logical
consistency across an extended spoken discourse.

The gap between ICC(2,1) and ICC(2,k) is expected and
informative: while individual judges may disagree on the
absolute scores assigned to a given debater, the
\textit{average} of five judges' ratings provides a
reliable consensus. This is precisely the aggregation
strategy adopted in this study, where individual judge
scores are averaged to produce the expert consensus rankings
used in the evaluation experiments. The high ICC(2,k) and
ICC(3,k) values confirm that this aggregation yields a
stable and trustworthy reference standard.

Mean pairwise Spearman ($\rho = 0.716$) and Pearson ($r =
0.692$) correlations further corroborate these findings,
indicating strong overall agreement in the relative
ordering of debaters across judges. These agreement levels
are comparable to those reported in related evaluation
tasks, such as essay scoring and argument quality
assessment \citep{gretz2020large}.

\subsection{Qualitative Judges' Notes}

In addition to the structured evaluation form, the judges
also provided qualitative notes directly on the
transcription spreadsheets during their review. These
notes consist of detailed, in-context observations about
specific moments or behaviors exhibited by each debater,
often referencing particular utterances or segments of the
debate. This process resulted in a rich, multi-layered
dataset that combines structured ordinal scores with
unstructured qualitative feedback for nearly all debater
contributions. Figure~\ref{fig:judge_notes} presents
an illustrative example from Debate 1, showing both a
representative excerpt from a debater's speech and the
corresponding qualitative observations produced
independently by four of the five judges. In this example,
the judges converge on highlighting the debater's effective
use of concrete examples drawn from personal experience
(graphic design and programming), as well as the clarity
and organization of the argumentation. This convergence is
consistent with the inter-annotator agreement values
reported in Table~\ref{tab:iaa_detailed}, where Use of
Examples and Argumentation exhibit relatively high
agreement among the criteria (Krippendorff's $\alpha =
0.361$ and $\alpha = 0.376$, respectively). The qualitative
notes also represent a valuable resource for future
research, as they could be used to train or evaluate LLMs
on generating fine-grained, justification-level feedback
rather than holistic scores alone.

\begin{figure*}[t]
\centering
\fbox{\parbox{0.95\textwidth}{
\scriptsize

\textbf{Debate Excerpt (Debate 1, Debater 1):}\\[2pt]
\textit{``Eu acredito que as generativas são ferramentas
excelentes [...] desde que o ChatGPT surgiu, ele é
basicamente um professor, né [...] você tá com
dificuldade, pede para ele explicar de uma forma
diferente, isso é algo magnífico. Mas também
negativamente, no sentido de que [...] profissões que
antigamente não eram vistas como possivelmente
substituíveis agora são, como por exemplo designer
gráfico [...] Hoje em dia com poucos cliques usando IA
generativa, você consegue produzir algo original, entre
aspas, e pronto, alguma qualidade equivalente ao que
você conseguiria com seu trabalho próprio sem ajuda de
uma IA [...] eu tinha proposto um desafio para mim
mesmo, eu já trabalho programando, eu fiz, vou tentar
fazer um programa aqui totalmente só usando as IAs
generativas [...] um programa que eu ia demorar eu acho
que um mês para fazer, programando sozinho, eu consegui
desenvolver em quatro dias, usando as inteligências
artificiais [...] então acho que isso é algo perigoso,
porque, por exemplo, é a questão de, como teve com a
revolução industrial né, a questão da substituição do
homem pela máquina.''}\\[6pt]

\textbf{Expert Judge Qualitative Notes for Debater 1:}
\\[2pt]
\begin{tabular}{cp{0.85\textwidth}}
\toprule
\textbf{Judge} & \textbf{Observation} \\
\midrule
1 & Excellent argumentative construction with clear
and pertinent examples. Good use of language. \\[2pt]
2 & Used examples, good use of language, considered
different scenarios, demonstrated mastery of the
topic, answered the question in its entirety. \\[2pt]
3 & Justifies his opinion and uses examples. He is
organized and clear in presenting his ideas. \\[2pt]
5 & Organizes his argument and uses examples to
illustrate his point of view. Easy to understand.
(Audio quality issues slightly hinder
comprehension.) \\
\bottomrule
\end{tabular}
}}
\caption{Illustrative example of a debater's speech
excerpt (shown in its original Brazilian Portuguese)
alongside the independent qualitative observations from
four of the five expert judges (translated to English).
All judges highlighted the debater's effective use of
examples and clear argumentation, illustrating the type
of multi-perspective qualitative feedback captured in
the DEBISS-eval benchmark.}
\label{fig:judge_notes}
\end{figure*}

\subsection{Data Availability}
\label{subsec:availability}

The complete DEBISS-eval benchmark, including debate
transcriptions, participant self-assessments, expert
annotations, evaluation guidelines, and all code used in the
experiments reported in this paper, is publicly available at 
\url{https://github.com/AINDA-Project-UFCG/DEBISS-Eval}

\section{Methodology}
\label{sec:methodology}

This section describes the experimental design employed to
evaluate the extent to which commercial LLMs can approximate
human judgments of debate quality using the DEBISS-eval
benchmark. We present an overview of the experimental pipeline
(Section~\ref{subsec:overview}), the models and their
configurations (Section~\ref{subsec:models}), the instruction
design (Section~\ref{subsec:instructions}), the evaluation
metrics (Section~\ref{subsec:metrics}), and the statistical
analysis procedures (Section~\ref{subsec:statistical}).

\subsection{Experimental Overview}
\label{subsec:overview}

The experimental pipeline consists of three stages, as
illustrated in Figure~\ref{fig:pipeline}. In the first
stage, each debate transcription from the DEBISS corpus
is paired with an evaluation instruction and submitted
to an LLM via its respective API. In the second stage,
the LLM produces scores for each debater according to
the specification defined by the instruction. These
scores are then converted into within-group rankings
using the same competition ranking procedure described
in Section~\ref{subsec:selfassessment}. In the third
stage, the LLM-generated rankings are compared against
two expert consensus references: the consensus ranking
derived from the five expert judges and the ranking
derived from participants' self-assessments. This
comparison is performed using a suite of ranking
evaluation metrics described in
Section~\ref{subsec:metrics}.

The experiment follows a full factorial design crossing
three models with four instruction variants, yielding 12
experimental conditions. Each condition is applied to all
16 debates in the corpus. To ensure reliability of the
LLM outputs, each evaluation was repeated three times,
and the final scores for each debater were computed as
the arithmetic mean of the three runs. This procedure
accounts for potential variability in LLM responses
across executions, yielding a total of 576 individual
API calls ($3$ models $\times$ $4$ instructions $\times$
$16$ debates $\times$ $3$ runs).

\begin{figure}[t]
\centering
\fbox{\parbox{0.95\columnwidth}{
\small
\textbf{Stage 1: Input}\\
Debate transcription + Evaluation instruction
$\rightarrow$ LLM API\\[4pt]
\textbf{Stage 2: LLM Assessment ($\times$ 3 runs)}\\
LLM $\rightarrow$ Scores per debater (Run 1, 2, 3)
$\rightarrow$ Averaged scores $\rightarrow$
Within-group ranking\\[4pt]
\textbf{Stage 3: Evaluation}\\
LLM ranking vs. Expert ranking $\rightarrow$ Metrics\\
LLM ranking vs. Self-assessment ranking
$\rightarrow$ Metrics
}}
\caption{Overview of the experimental pipeline. Each
debate is processed independently under each of the 12
experimental conditions (3 models $\times$ 4
instructions). Each condition is executed three times,
and the final debater scores are computed as the
arithmetic mean of the three runs before ranking,
yielding a total of 576 API calls.}
\label{fig:pipeline}
\end{figure}

\subsection{Models and Configuration}
\label{subsec:models}

Three commercially available LLMs were selected for this study, 
representing the leading model families available at the 
time of the experiments. The models used were GPT-4o 
(gpt-4o-2024-08-06) from OpenAI, Gemini 2.5 Flash 
(gemini-2.5-flash) from Google, and Claude Opus 4 
(claude-opus-4-20250514) from Anthropic. All models 
were accessed through their respective commercial APIs.

All models were configured with a temperature of $0.0$.
Although this setting is intended to produce
deterministic outputs, preliminary experiments revealed
that commercial LLM APIs do not guarantee perfectly
identical responses across repeated calls, even at zero
temperature. This observation is consistent with findings
reported by \citet{stureborg2024largelanguagemodelsinconsistent}. To mitigate this
variability and ensure robust results, each evaluation
was executed three times, and the final debater scores
were computed as the arithmetic mean of the three runs
before being converted into rankings. This averaging
procedure reduces the influence of stochastic
fluctuations on the final assessment. The complete
debate transcription was provided as input in each API
call, along with the evaluation instruction. All
instructions and expected outputs were specified in
English, while the debate transcriptions remained in
their original Brazilian Portuguese. This cross-lingual
setup reflects a practical scenario in which standardized
evaluation protocols are applied to content in diverse
languages.

It is important to note that all three models are
closed-source, meaning that their training data,
architectures, and fine-tuning procedures are not
publicly disclosed. Consequently, any observed
differences in performance across models should be
interpreted as empirical observations rather than as
evidence attributable to specific architectural or
training choices. This limitation is discussed further
in Section~\ref{sec:discussion}.

\subsection{Instruction Design}
\label{subsec:instructions}

To examine the sensitivity of LLM assessments to the level
of structure and specificity in the evaluation instructions,
we designed four instruction variants. Rather than
representing an exercise in prompt optimization, these
variants were conceived as points along a spectrum from fully
unconstrained to highly structured evaluation, reflecting
realistic scenarios in which educators may provide varying
levels of guidance to an automated assessment system. All four
instructions share a common preamble that establishes the
evaluation context and requests the LLM to adopt the role of
a debate judge. They differ in how evaluation criteria are
specified and how scores are elicited.
Table~\ref{tab:instructions} provides a comparative overview,
and the complete instruction texts are available in
Appendix~\ref{app:prompts}.

\begin{table*}[t]
\centering
\caption{Comparative overview of the four evaluation
instruction variants. All instructions share a common
preamble establishing the debate judge role and requesting
structured JSON output.}
\label{tab:instructions}
\begin{tabular}{clllp{5.5cm}}
\toprule
\textbf{ID} & \textbf{Criteria} & \textbf{Scoring} &
\textbf{Granularity} & \textbf{Description} \\
\midrule
1 & Model-determined & 0--10 holistic & Low &
The model freely determines evaluation criteria and assigns
a single overall score per debater. \\[4pt]
2 & Predefined (9 criteria) & 0--10 per criterion & Medium &
Nine criteria aligned with the expert judges' rubric are
provided. The model scores each criterion independently. \\[4pt]
3 & Event-based & Positive $-$ Negative & High &
The model identifies positive and negative discursive events
for each debater. The overall score is computed as the
difference between positive and negative event counts. \\[4pt]
4 & Rubric-based (Likert) & $-3$ to $+3$ per aspect & High &
Each evaluation aspect is rated on a seven-point scale from
$-3$ (strongly negative) to $+3$ (strongly positive). The
overall score is the sum across all aspects. \\
\bottomrule
\end{tabular}
\end{table*}

\textbf{Instruction 1 (Unconstrained)} provides minimal
guidance, allowing the model to determine its own evaluation
criteria. The model is asked to analyze each debater's
performance and assign a single holistic score on a 0--10
scale, along with a written justification. This variant
serves as a baseline, capturing the model's default
evaluative behavior without external criteria.

\textbf{Instruction 2 (Criteria-Aligned)} specifies nine
evaluation criteria that mirror those used by the expert
human judges: Organization and Clarity, Use of Examples,
Argumentation, Coherence, Persuasion, Engagement,
Adaptability, Preparation, and Mastery of the Topic.
The model assigns a score from 0 to 10 for each criterion
independently, and an overall score is derived from these
individual assessments. This variant tests whether
explicitly providing the same evaluative framework used by
human judges improves alignment with their assessments.

\textbf{Instruction 3 (Event-Based)} adopts a qualitative
analytical approach in which the model is asked to identify
specific positive and negative discursive events for each
debater. Positive events include instances such as
effective use of examples, strong counter-argumentation, and
clear organization, while negative events include logical
fallacies, lack of evidence, and incoherent reasoning. The
overall score for each debater is computed as the difference
between the number of positive and negative events
identified. This variant tests whether a more granular,
evidence-based approach yields better alignment with human
judgments.

\textbf{Instruction 4 (Rubric-Based)} provides a detailed
rubric in which each evaluation aspect is rated on a
seven-point Likert-type scale ranging from $-3$ (strongly
negative) to $+3$ (strongly positive). The overall score
is computed as the sum of ratings across all aspects for
each debater. This variant represents the most structured
evaluation protocol, testing whether fine-grained,
standardized rubrics improve the quality of automated
assessments.

Across all four instruction variants, the LLM output was
requested in structured JSON format to facilitate automated
parsing and analysis. Each instruction explicitly
requested both numerical scores and textual justifications
for the assigned evaluations.

\subsection{Evaluation Metrics}
\label{subsec:metrics}

To assess the alignment between LLM-generated rankings and
the expert consensus human rankings, we employ six complementary
metrics. The use of multiple metrics provides a more
comprehensive picture of alignment, as each metric captures
a different aspect of ranking quality.

\textbf{Winners Accuracy (W-Acc)} measures the proportion of
debates in which the LLM correctly identifies the
top-ranked debater according to the expert consensus. Formally,
for a set of $D$ debates:
\begin{equation}
\text{W-Acc} = \frac{1}{D} \sum_{d=1}^{D}
\mathbb{1}[\hat{r}_d^{(1)} = r_d^{(1)}]
\end{equation}
where $\hat{r}_d^{(1)}$ is the LLM's top-ranked debater
and $r_d^{(1)}$ is the expert consensus top-ranked debater in
debate $d$.

\textbf{Debaters Accuracy (D-Acc)} extends Winners Accuracy
to the full ranking, measuring the proportion of individual
rank positions correctly predicted across all debates and
all debaters:
\begin{equation}
\text{D-Acc} = \frac{1}{\sum_{d=1}^{D} n_d}
\sum_{d=1}^{D} \sum_{i=1}^{n_d}
\mathbb{1}[\hat{r}_d^{(i)} = r_d^{(i)}]
\end{equation}
where $n_d$ is the number of debaters in debate $d$.

\textbf{Mean Reciprocal Rank (MRR)} evaluates how highly the
expert consensus winner is ranked by the LLM, rewarding models
that place the true winner near the top even when not in the
first position:
\begin{equation}
\text{MRR} = \frac{1}{D} \sum_{d=1}^{D}
\frac{1}{\text{rank}_d(\hat{r}, r^{(1)})}
\end{equation}
where $\text{rank}_d(\hat{r}, r^{(1)})$ is the position of
the expert consensus winner in the LLM's ranking for debate $d$.

\textbf{Normalized Discounted Cumulative Gain (NDCG)}
measures the quality of the full ranking by assigning higher
importance to correctly ranked positions near the top
\citep{jarvelin2002cumulated}:
\begin{equation}
\text{NDCG} = \frac{1}{D} \sum_{d=1}^{D}
\frac{\text{DCG}_d}{\text{IDCG}_d}
\end{equation}
where $\text{DCG}_d = \sum_{i=1}^{n_d}
\frac{2^{rel_i} - 1}{\log_2(i+1)}$ and $\text{IDCG}_d$ is
the DCG of the ideal (expert consensus) ranking. It is important
to note that NDCG values tend to be naturally high when the
number of items to rank is small. In the present study, each
debate involves only 3 to 5 debaters, which means that even
moderately accurate rankings can produce NDCG values above
$0.80$. This characteristic should be considered when
interpreting the results.

\textbf{Kendall's $\tau$} measures the ordinal association
between two rankings by counting the number of concordant
and discordant pairs \citep{10.1093/biomet/30.1-2.81}:
\begin{equation}
\tau = \frac{C - D}{\binom{n}{2}}
\end{equation}
where $C$ is the number of concordant pairs and $D$ the
number of discordant pairs. Values range from $-1$ (complete
disagreement) to $+1$ (complete agreement).

\textbf{Spearman's $\rho$} assesses the monotonic
relationship between two rankings by computing the Pearson
correlation between the rank values
\citep{spearman1961proof}:
\begin{equation}
\rho = 1 - \frac{6 \sum_{i=1}^{n} d_i^2}{n(n^2 - 1)}
\end{equation}
where $d_i$ is the difference between the two ranks for
item $i$. Like Kendall's $\tau$, values range from $-1$ to
$+1$.

The first four metrics (W-Acc, D-Acc, MRR, and NDCG) focus on position-level correctness, with particular emphasis on the top of the ranking, whereas Kendall's $\tau$ and Spearman's $\rho$ capture the overall ordinal association between rankings. Using both families of metrics provides a more complete assessment of ranking alignment. Since all rankings are derived using standard competition ranking, more than one debater may share the first position in a ranking. For W-Acc, a prediction is considered correct if any debater ranked first by the LLM is among the debaters tied for first place in the reference ranking. Analogously, for MRR, $\mathrm{rank}_d(\hat{r}, r^{(1)})$ is taken as the best position in the LLM ranking attained by any of the reference first-place debaters. Under this procedure, each debate contributes exactly once to both metrics, regardless of ties.

\subsection{Statistical Analysis}
\label{subsec:statistical}

The three repeated runs per experimental condition serve
a dual purpose. First, the averaged scores provide more
robust debater rankings than any single run, reducing the
impact of stochastic output variability. Second, the
individual runs enable analysis of intra-model
consistency.

\subsubsection{Intra-Run Consistency}

To quantify how stable each model's assessments are
across repeated executions, we computed the mean pairwise
Kendall's $\tau$ between the rankings produced by each
pair of runs within the same experimental condition.
Table~\ref{tab:intra_run} reports these values alongside
the percentage of debates in which all three runs
produced identical rankings.

\begin{table}[t]
\centering
\caption{Intra-run consistency across the three repeated
executions per experimental condition, measured by mean
pairwise Kendall's $\tau$ and the percentage of debates
producing identical rankings across all three runs.}
\label{tab:intra_run}
\resizebox{\columnwidth}{!}{%
{\scriptsize
\begin{tabular}{lcccccc}
\toprule
& \multicolumn{2}{c}{\textbf{Claude}}
& \multicolumn{2}{c}{\textbf{Gemini}}
& \multicolumn{2}{c}{\textbf{GPT-4o}} \\
\cmidrule(lr){2-3} \cmidrule(lr){4-5} \cmidrule(lr){6-7}
\textbf{Instr.} & $\tau$ & \% Id.
& $\tau$ & \% Id. & $\tau$ & \% Id. \\
\midrule
1 & 0.96 & 79\% & 0.84 & 52\% & 0.79 & 67\% \\
2 & 0.91 & 75\% & 0.85 & 62\% & 0.91 & 79\% \\
3 & 0.77 & 25\% & 0.85 & 75\% & 0.55 & 35\% \\
4 & 0.87 & 75\% & 0.87 & 71\% & 0.80 & 38\% \\
\midrule
\textbf{Overall} & 0.88 & 64\% & 0.85 & 65\%
& 0.76 & 55\% \\
\bottomrule
\end{tabular}
}%
}
\end{table}

Overall, intra-run consistency is high, with a mean
$\tau = 0.83$ across all conditions and 61\% of
condition-debate pairs producing identical rankings
across all three runs. This level of consistency is
noteworthy given that all models were configured with a
temperature of $0.0$, which is nominally intended to
produce deterministic outputs. The observed variability
confirms that commercial LLM APIs do not guarantee
perfectly identical responses across repeated calls,
even at zero temperature, consistent with findings
reported by \citet{stureborg2024largelanguagemodelsinconsistent}.

Among the models, Claude exhibits the highest
consistency (mean $\tau = 0.88$, 64\% identical),
followed by Gemini ($\tau = 0.85$, 65\% identical) and
GPT-4o ($\tau = 0.76$, 55\% identical). A notable
outlier is GPT-4o with Instruction 3 (event-based),
which achieves only $\tau = 0.55$ and 35\% identical
rankings, the lowest consistency of any condition. This
suggests that the event-counting mechanism in
Instruction 3 amplifies stochastic variability in
GPT-4o's outputs, as small differences in which events
are identified across runs can cascade into
substantially different overall scores and rankings.
Claude with Instruction 3 also shows reduced consistency
($\tau = 0.77$, 25\% identical), though to a lesser
degree than GPT-4o. Interestingly, Gemini maintains
stable consistency across all instruction variants
($\tau = 0.84$--$0.87$), suggesting greater robustness
to variations in instruction design.

\subsubsection{Hypothesis Testing}

To assess whether the observed differences across
experimental conditions are statistically meaningful, we
conducted non-parametric tests on the per-debate metric
values using the averaged (three-run) rankings. Given the
relatively small number of debates ($D = 16$) and the
non-normal distribution of ranking metrics, we employed
the Friedman test for omnibus comparisons across multiple
conditions and the Wilcoxon signed-rank test for pairwise
comparisons. To control for the inflated Type I error rate
resulting from 36 pairwise Wilcoxon tests (6 instruction
pairs $\times$ 4 metrics $+$ 3 model pairs $\times$ 4
metrics), all $p$-values were adjusted using the
Benjamini-Hochberg false discovery rate (FDR) procedure
\citep{https://doi.org/10.1111/j.2517-6161.1995.tb02031.x}. Results are reported at a
significance level of $\alpha = 0.05$ applied to the
adjusted $p$-values. Effect sizes are reported as $r = Z /
\sqrt{N}$, where $Z$ is the standardized test statistic
and $N$ is the number of paired observations.

Table~\ref{tab:stat_friedman} reports the Friedman test
results for Kendall's $\tau$ on the hard vote reference.
None of the Friedman tests reached statistical
significance at $\alpha = 0.05$, indicating that neither
model selection nor instruction design produces reliably
different ranking quality when assessed across all 16
debates. However, several comparisons approach
significance ($p < 0.10$), particularly the comparison
across models within Instruction 2 ($p = 0.084$) and the
comparison across instructions within each model (Claude:
$p = 0.094$; Gemini: $p = 0.069$; GPT-4o: $p = 0.072$).
The Friedman test for GPT-4o reached significance on
Spearman's $\rho$ ($\chi^2 = 9.040$, $p = 0.029$),
suggesting that instruction design significantly affects
GPT-4o's ranking quality. With a larger corpus, the
remaining trends may emerge as significant differences.

\begin{table}[t]
\centering
\caption{Friedman tests comparing Kendall's $\tau$
across models (per instruction) and across instructions
(per model) on expert hard vote reference.
$^{*}p < 0.05$, $^{**}p < 0.01$.}
\label{tab:stat_friedman}
\resizebox{\columnwidth}{!}{%
{\scriptsize
\begin{tabular}{llcc}
\toprule
\textbf{Comparison} & \textbf{Factor} &
\textbf{$\chi^2$} & \textbf{$p$} \\
\midrule
Instruction 1 & Across models & 1.459 & 0.482 \\
Instruction 2 & Across models & 4.955 & 0.084 \\
Instruction 3 & Across models & 2.923 & 0.232 \\
Instruction 4 & Across models & 1.217 & 0.544 \\
\midrule
Claude  & Across instructions & 6.402 & 0.094 \\
Gemini  & Across instructions & 7.093 & 0.069 \\
GPT-4o  & Across instructions & 6.987 & 0.072 \\
\bottomrule
\end{tabular}
}%
}
\end{table}

Pairwise Wilcoxon signed-rank tests, after FDR correction,
revealed only two statistically significant differences,
both involving the contrast between Instructions 3 and 4,
as summarized in Table~\ref{tab:stat_wilcoxon}.
Instruction 3 (event-based) produced significantly worse
rankings than Instruction 4 (rubric-based) on both
Kendall's $\tau$ ($p_{\text{adj}} = 0.034$, $r = 0.448$,
medium effect) and Spearman's $\rho$ ($p_{\text{adj}} =
0.034$, $r = 0.464$, medium effect). Three additional
comparisons that were significant before correction did
not survive FDR adjustment: Instruction 3 vs. 4 on
Debaters Accuracy ($p_{\text{raw}} = 0.006$,
$p_{\text{adj}} = 0.073$), Instruction 2 vs. 3 on
Spearman's $\rho$ ($p_{\text{raw}} = 0.028$,
$p_{\text{adj}} = 0.205$), and Claude vs. GPT-4o on
Spearman's $\rho$ ($p_{\text{raw}} = 0.019$,
$p_{\text{adj}} = 0.167$). While these results did not
reach adjusted significance, their medium effect sizes
($r = 0.29$--$0.40$) suggest potentially meaningful
differences that the current sample size may lack
statistical power to confirm.

\begin{table}[t]
\centering
\caption{Pairwise Wilcoxon signed-rank tests yielding
$p_{\text{raw}} < 0.05$ on expert hard vote reference.
$p$-values are corrected for multiple comparisons using
the Benjamini-Hochberg (FDR) procedure across all 36
pairwise tests conducted. Effect size
$r = Z / \sqrt{N}$. Only comparisons surviving FDR
correction ($p_{\text{adj}} < 0.05$) are considered
statistically significant.}
\label{tab:stat_wilcoxon}
\resizebox{\columnwidth}{!}{%
{\scriptsize
\begin{tabular}{llccccc}
\toprule
\textbf{Comparison} & \textbf{Metric} &
\textbf{$W$} & \textbf{$p_{\text{raw}}$} &
\textbf{$p_{\text{adj}}$} & \textbf{$r$} &
\textbf{Effect} \\
\midrule
Instr. 3 vs. 4 & $\tau$ & 145.5 & 0.002 &
0.034$^{*}$ & 0.448 & medium \\
Instr. 3 vs. 4 & $\rho$ & 139.0 & 0.001 &
0.034$^{*}$ & 0.464 & medium \\
\midrule
Instr. 3 vs. 4 & D-Acc & 76.5 & 0.006 &
0.073 & 0.396 & medium \\
Instr. 2 vs. 3 & $\rho$ & 193.5 & 0.028 &
0.205 & 0.316 & medium \\
Claude vs. GPT-4o & $\rho$ & 309.0 & 0.019 &
0.167 & 0.294 & small \\
\bottomrule
\end{tabular}
}%
}
\end{table}

These results should be interpreted cautiously given the
limited sample size ($D = 16$ debates). With only 48
paired observations per instruction comparison and 64 per
model comparison, the Wilcoxon test has limited power to
detect small or moderate effect sizes.

\section{Results}
\label{sec:results}

This section presents the experimental results. RQ1, concerning the reliability of expert judgments, is addressed by the inter-annotator agreement analysis reported in Section~\ref{subsubsec:iaa}. RQ2 is addressed in two parts: Section~\ref{subsec:res_expert} examines the alignment between LLM assessments and expert judge rankings, and Section~\ref{subsec:res_self} compares LLM assessments against participant self-evaluations. Section~\ref{subsec:res_sensitivity} addresses RQ3 by analyzing the sensitivity of results to model selection and instruction design. In all comparisons, the human evaluations (expert or self-assessment) serve as the reference standard, and LLM outputs are the predictions being evaluated. Due to incomplete questionnaire responses, debates 4 and 15 were excluded from all analyses involving self-assessment data.

\subsection{LLM Assessments vs. Expert Judges}
\label{subsec:res_expert}

To aggregate the five individual expert judge rankings
into a single consensus ranking, we employ two
complementary strategies. In rank-then-aggregate (\textit{hard voting}), each
judge produces an independent ranking, and the consensus
is determined by averaging the individual ranks and
re-ranking accordingly. In aggregate-then-rank (\textit{soft voting}), the
judges' raw scores are averaged, and the consensus
ranking is derived from these mean scores. Both
approaches are reported to ensure robustness of the
findings.

Tables~\ref{tab:results_expert_hard}
and~\ref{tab:results_expert_soft} present the alignment
between LLM-generated rankings and the consensus expert
rankings across all 12 experimental conditions (3 models
$\times$ 4 instructions). The reported values represent
the mean across all debates, computed from the averaged
three-run rankings as described in
Section~\ref{subsec:statistical}.

\begin{table*}[t]
\centering
\caption{Alignment between LLM rankings and expert judge
consensus (hard vote) across 16 debates. Best values per
instruction in bold.}
\label{tab:results_expert_hard}
{\scriptsize
\begin{tabular}{cl|cccccc}
\toprule
\textbf{Instr.} & \textbf{Model} & \textbf{W-Acc} &
\textbf{D-Acc} & \textbf{MRR} & \textbf{NDCG} &
\textbf{$\tau$} & \textbf{$\rho$} \\
\midrule
\multirow{3}{*}{1}
 & Claude & 0.438 & 0.382 & 0.677 & 0.889
 & 0.458 & \textbf{0.580} \\
 & Gemini & \textbf{0.562} & \textbf{0.465}
 & \textbf{0.734} & \textbf{0.899}
 & \textbf{0.491} & 0.573 \\
 & GPT-4o & 0.438 & 0.433 & 0.690 & 0.868
 & 0.425 & 0.466 \\
\midrule
\multirow{3}{*}{2}
 & Claude & \textbf{0.438} & 0.373
 & \textbf{0.708} & \textbf{0.899}
 & 0.492 & \textbf{0.639} \\
 & Gemini & 0.375 & 0.334 & 0.630 & 0.850
 & 0.365 & 0.430 \\
 & GPT-4o & \textbf{0.438} & \textbf{0.492}
 & 0.682 & 0.876 & \textbf{0.512} & 0.594 \\
\midrule
\multirow{3}{*}{3}
 & Claude & \textbf{0.500} & 0.368
 & \textbf{0.729} & \textbf{0.885}
 & 0.419 & \textbf{0.521} \\
 & Gemini & \textbf{0.500} & \textbf{0.446}
 & 0.710 & 0.873 & \textbf{0.438} & 0.501 \\
 & GPT-4o & 0.250 & 0.328 & 0.708 & 0.788
 & 0.233 & 0.243 \\
\midrule
\multirow{3}{*}{4}
 & Claude & 0.562 & 0.452 & 0.760 & 0.913
 & 0.514 & 0.603 \\
 & Gemini & \textbf{0.625} & \textbf{0.477}
 & \textbf{0.781} & \textbf{0.924}
 & \textbf{0.581} & \textbf{0.670} \\
 & GPT-4o & 0.438 & 0.503 & 0.710 & 0.858
 & 0.450 & 0.516 \\
\bottomrule
\end{tabular}
}
\end{table*}

\begin{table*}[t]
\centering
\caption{Alignment between LLM rankings and expert judge
consensus (soft vote) across 16 debates. Best values per
instruction in bold.}
\label{tab:results_expert_soft}
{\scriptsize
\begin{tabular}{cl|cccccc}
\toprule
\textbf{Instr.} & \textbf{Model} & \textbf{W-Acc} &
\textbf{D-Acc} & \textbf{MRR} & \textbf{NDCG} &
\textbf{$\tau$} & \textbf{$\rho$} \\
\midrule
\multirow{3}{*}{1}
 & Claude & 0.500 & 0.401 & 0.719 & 0.900
 & 0.490 & 0.616 \\
 & Gemini & \textbf{0.625} & \textbf{0.468}
 & \textbf{0.776} & \textbf{0.911}
 & \textbf{0.523} & \textbf{0.617} \\
 & GPT-4o & 0.500 & 0.458 & 0.731 & 0.883
 & 0.462 & 0.518 \\
\midrule
\multirow{3}{*}{2}
 & Claude & \textbf{0.500} & 0.407
 & \textbf{0.740} & \textbf{0.906}
 & 0.525 & \textbf{0.661} \\
 & Gemini & 0.438 & 0.353 & 0.672 & 0.869
 & 0.426 & 0.502 \\
 & GPT-4o & \textbf{0.500} & \textbf{0.495}
 & 0.714 & 0.883 & \textbf{0.525} & 0.602 \\
\midrule
\multirow{3}{*}{3}
 & Claude & \textbf{0.562} & 0.399
 & \textbf{0.771} & \textbf{0.896}
 & 0.467 & \textbf{0.570} \\
 & Gemini & \textbf{0.562} & \textbf{0.449}
 & 0.752 & 0.892 & \textbf{0.501} & 0.579 \\
 & GPT-4o & 0.312 & 0.344 & 0.750 & 0.795
 & 0.226 & 0.240 \\
\midrule
\multirow{3}{*}{4}
 & Claude & 0.625 & 0.499 & 0.792 & 0.921
 & 0.560 & 0.638 \\
 & Gemini & \textbf{0.688} & \textbf{0.521}
 & \textbf{0.823} & \textbf{0.939}
 & \textbf{0.653} & \textbf{0.741} \\
 & GPT-4o & 0.500 & 0.506 & 0.742 & 0.866
 & 0.461 & 0.519 \\
\bottomrule
\end{tabular}
}
\end{table*}

Several observations emerge from these results. First,
across all conditions, NDCG values are consistently
above $0.78$, with most configurations exceeding $0.85$.
However, as discussed in Section~\ref{subsec:metrics},
this metric tends to yield elevated values when the
number of items to rank is small (3 to 5 debaters per
group), and therefore should not be interpreted in
isolation. The more discriminative metrics reveal a more
nuanced picture: even the best-performing condition for
Winners Accuracy (Gemini with Instruction 4, hard vote:
W-Acc $= 0.625$) correctly identifies the top-ranked
debater in approximately 63\% of debates, while exact
position accuracy across all debaters remains modest
(best D-Acc $= 0.503$, GPT-4o with Instruction 4).

The rank correlation metrics provide complementary
insights. The highest correlations against the hard vote
reference were achieved by Gemini with Instruction 4
($\tau = 0.581$, $\rho = 0.670$), indicating a moderate
to strong monotonic relationship between the
LLM-generated and expert rankings. This suggests that
even when the LLM does not place every debater in the
exact correct position, the overall ordering tends to be
consistent with expert judgments.

The results are broadly consistent across the two
aggregation methods (hard and soft vote). Under soft
voting, the best-performing condition is again Gemini
with Instruction 4, achieving the highest values across
most metrics (W-Acc $= 0.688$, $\tau = 0.653$, $\rho =
0.741$). This consistency across aggregation methods
strengthens confidence in the observed patterns.

To contextualize these results,
Table~\ref{tab:self_vs_expert} reports the alignment
between participant self-assessment rankings and expert
judge rankings, serving as a human baseline.

\begin{table}[t]
\centering
\caption{Human baseline: alignment between participant
self-assessment rankings and expert judge consensus
rankings.}
\label{tab:self_vs_expert}
\resizebox{\columnwidth}{!}{%
{\scriptsize
\begin{tabular}{lcccccc}
\toprule
\textbf{Aggreg.} & \textbf{W-Acc} & \textbf{D-Acc} &
\textbf{MRR} & \textbf{NDCG} & \textbf{$\tau$} &
\textbf{$\rho$} \\
\midrule
Hard Vote & 0.556 & 0.550 & 0.845 & 0.955 & 0.637
& 0.694 \\
Soft Vote & 0.529 & 0.317 & 0.810 & 0.939 & 0.582
& 0.659 \\
\bottomrule
\end{tabular}
}%
}
\end{table}

Self-assessments achieve W-Acc $= 0.556$ and $\tau =
0.637$ against the hard vote reference. The best LLM
condition (Gemini with Instruction 4) approaches but does
not exceed this baseline on rank correlation ($\tau =
0.581$ vs. $0.637$), though it surpasses it on Winners
Accuracy ($0.625$ vs. $0.556$). This comparison suggests
that the best LLM configurations approximate expert
judgments at a level broadly comparable to participants'
own self-reflective evaluations, performing better on
some metrics and worse on others.

\subsection{LLM Assessments vs. Self-Evaluations}
\label{subsec:res_self}

Table~\ref{tab:results_self} presents the alignment
between LLM-generated rankings and participant
self-assessment rankings across the 14 debates for which
self-assessment data was available.

\begin{table*}[t]
\centering
\caption{Alignment between LLM rankings and participant
self-assessment rankings across 14 debates. Best values
per instruction in bold.}
\label{tab:results_self}
{\scriptsize
\begin{tabular}{cl|cccccc}
\toprule
\textbf{Instr.} & \textbf{Model} & \textbf{W-Acc} &
\textbf{D-Acc} & \textbf{MRR} & \textbf{NDCG} &
\textbf{$\tau$} & \textbf{$\rho$} \\
\midrule
\multirow{3}{*}{1}
 & Claude & \textbf{0.722} & 0.433
 & \textbf{0.964} & 0.960 & \textbf{0.677}
 & \textbf{0.740} \\
 & Gemini & 0.647 & \textbf{0.467} & 0.893
 & \textbf{0.969} & 0.667 & 0.717 \\
 & GPT-4o & 0.500 & 0.333 & 0.821 & 0.943
 & 0.443 & 0.489 \\
\midrule
\multirow{3}{*}{2}
 & Claude & \textbf{0.765} & \textbf{0.433}
 & \textbf{0.964} & \textbf{0.981}
 & \textbf{0.668} & \textbf{0.733} \\
 & Gemini & 0.529 & 0.300 & 0.798 & 0.947
 & 0.542 & 0.625 \\
 & GPT-4o & 0.706 & 0.367 & 0.929 & 0.979
 & 0.575 & 0.652 \\
\midrule
\multirow{3}{*}{3}
 & Claude & \textbf{0.600} & 0.417
 & \textbf{0.881} & \textbf{0.947}
 & \textbf{0.669} & \textbf{0.744} \\
 & Gemini & 0.389 & 0.333 & 0.743 & 0.781
 & 0.473 & 0.551 \\
 & GPT-4o & 0.462 & \textbf{0.483}
 & \textbf{0.881} & 0.920 & 0.450 & 0.487 \\
\midrule
\multirow{3}{*}{4}
 & Claude & 0.529 & 0.375 & 0.909 & 0.763
 & \textbf{0.708} & \textbf{0.782} \\
 & Gemini & 0.529 & 0.339 & 0.833 & 0.856
 & 0.686 & 0.753 \\
 & GPT-4o & \textbf{0.632} & \textbf{0.500}
 & \textbf{0.929} & \textbf{0.971}
 & 0.606 & 0.682 \\
\bottomrule
\end{tabular}
}
\end{table*}

Comparing Tables~\ref{tab:results_expert_hard}
and~\ref{tab:results_self} reveals a notable pattern:
LLM-generated rankings tend to show higher alignment with
self-assessment rankings than with expert judge rankings
across most conditions. For instance, Claude with
Instruction 2 achieves W-Acc $= 0.765$ and $\rho =
0.733$ against self-assessments, compared to W-Acc $=
0.438$ and $\rho = 0.639$ against expert hard vote.
Similarly, Claude with Instruction 1 reaches W-Acc $=
0.722$ and MRR $= 0.964$ against self-assessments,
substantially higher than the corresponding W-Acc $=
0.438$ and MRR $= 0.677$ against expert hard vote.

This pattern admits multiple interpretations. One
possibility is that self-assessments, being produced by
the debaters themselves after participating in the
discussion, are more directly anchored in observable
discourse features that LLMs can also detect, such as
speaking frequency, response to questions, and perceived
argument strength. Expert judges, by contrast, may apply
more nuanced and less surface-level criteria that are
harder for automated systems to capture. An alternative
explanation is that both LLMs and participants share
certain biases, such as associating higher verbal
fluency or participation volume with better performance,
that trained expert judges are able to look beyond.
Disentangling these explanations would require a more
detailed qualitative analysis, which we leave for future
work.

\subsection{Sensitivity Analysis}
\label{subsec:res_sensitivity}

To address RQ3, we analyze the relative influence of
model selection and instruction design on assessment
quality. The statistical significance of the observed
differences is assessed using the non-parametric tests
described in Section~\ref{subsec:statistical} and
reported in Tables~\ref{tab:stat_friedman}
and~\ref{tab:stat_wilcoxon}.

\subsubsection{Effect of Model Selection}

When aggregated across all instruction variants (using
expert hard vote as reference), no single model dominates
across all metrics. Gemini achieves the highest Winners
Accuracy in Instructions 1 (W-Acc $= 0.562$) and 4
(W-Acc $= 0.625$), Claude leads in rank correlations for
Instructions 2 ($\rho = 0.639$) and 3 ($\rho = 0.521$),
and GPT-4o achieves competitive Debaters Accuracy in
Instructions 2 (D-Acc $= 0.492$) and 4 (D-Acc $= 0.503$).
This complementarity suggests that each model may
emphasize different aspects of debate quality in its
assessment.

Friedman tests comparing the three models within each
instruction variant did not reveal statistically
significant differences for Kendall's $\tau$ in any
condition (all $p > 0.05$; Table~\ref{tab:stat_friedman}).
After FDR correction, no pairwise model comparison
reached statistical significance on any metric
(Table~\ref{tab:stat_wilcoxon}). The comparison between
Claude and GPT-4o on Spearman's $\rho$ showed the
smallest raw $p$-value among model comparisons
($p_{\text{raw}} = 0.019$, $r = 0.294$), but did not
survive correction ($p_{\text{adj}} = 0.167$). These
results suggest that the three models perform comparably
under the conditions tested in this study, though GPT-4o's
lower average performance, driven primarily by its poor
results with Instruction 3 ($\tau = 0.233$, $\rho =
0.243$), represents a trend that may reach significance
with a larger sample.

However, it is important to reiterate that all three
models are closed-source systems with undisclosed training
procedures. Therefore, these performance differences
should be interpreted as empirical observations under the
specific conditions of this experiment rather than as
generalizable insights into model capabilities.

\subsubsection{Effect of Instruction Design}

Table~\ref{tab:instruction_effect} presents mean metric
values per instruction variant, aggregated across all
three models using expert hard vote as reference.

\begin{table}[t]
\centering
\caption{Mean metric values per instruction variant,
aggregated across all three models (expert judges, hard
vote). Best values in bold.}
\label{tab:instruction_effect}
{\scriptsize
\begin{tabular}{ccccccc}
\toprule
\textbf{In.} & \textbf{W-Acc} & \textbf{D-Acc} &
\textbf{MRR} & \textbf{NDCG} & \textbf{$\tau$} &
\textbf{$\rho$} \\
\midrule
1 & 0.479 & 0.427 & 0.700 & 0.885
& 0.458 & 0.540 \\
2 & 0.417 & 0.400 & 0.673 & 0.875
& 0.456 & 0.554 \\
3 & 0.417 & 0.381 & 0.716 & 0.849
& 0.363 & 0.422 \\
4 & \textbf{0.542} & \textbf{0.477}
& \textbf{0.750} & \textbf{0.898}
& \textbf{0.515} & \textbf{0.596} \\
\bottomrule
\end{tabular}
}
\end{table}

Instruction 4 (rubric-based) achieves the best results
across all six metrics, with mean $\tau = 0.515$, $\rho =
0.596$, and W-Acc $= 0.542$. Instructions 1
(unconstrained) and 2 (criteria-aligned) perform
comparably in the mid-range, while Instruction 3
(event-based) consistently yields the weakest results
(mean $\tau = 0.363$, $\rho = 0.422$).

Friedman tests comparing the four instruction variants
within each model approached but did not reach
significance for Kendall's $\tau$ (Claude: $p = 0.094$;
Gemini: $p = 0.069$; GPT-4o: $p = 0.072$;
Table~\ref{tab:stat_friedman}). However, the Friedman
test for GPT-4o reached significance on Spearman's $\rho$
($\chi^2 = 9.040$, $p = 0.029$), suggesting that instruction design affects GPT-4o's ranking quality.

After FDR correction for multiple comparisons, the
contrast between Instruction 3 (event-based) and
Instruction 4 (rubric-based) emerged as the only
statistically significant pairwise difference in the
entire study, confirmed on both Kendall's $\tau$
($p_{\text{adj}} = 0.034$, $r = 0.448$) and Spearman's
$\rho$ ($p_{\text{adj}} = 0.034$, $r = 0.464$), both
with medium effect sizes (Table~\ref{tab:stat_wilcoxon}).
The same contrast on Debaters Accuracy showed a similar
trend ($p_{\text{raw}} = 0.006$, $r = 0.396$) but did
not survive correction ($p_{\text{adj}} = 0.073$). These
results confirm that the event-counting scoring mechanism
in Instruction 3 introduces systematic noise that
degrades assessment quality compared to the structured
rubric-based approach of Instruction 4.

No significant differences were found between
Instructions 1, 2, and 4 on any metric after correction,
suggesting that these three approaches produce comparable
ranking quality despite their substantial differences in
specificity and structure.

\subsubsection{Model $\times$ Instruction Interaction}

The interaction between model and instruction design
reveals noteworthy patterns. Gemini achieves its
strongest performance under Instruction 4 (W-Acc $=
0.625$, $\tau = 0.581$, $\rho = 0.670$) but shows
degradation with Instruction 2 ($\tau = 0.365$). Claude exhibits the most stable performance across instruction variants, with Kendall's $\tau$ ranging from 0.419 to 0.514 across all conditions. GPT-4o shows the largest
performance variance across instructions, ranging from
$\tau = 0.233$ (Instruction 3) to $\tau = 0.512$
(Instruction 2).

The poor performance of GPT-4o with Instruction 3
($\tau = 0.233$, $\rho = 0.243$) is particularly
noteworthy. This result, combined with the intra-run
consistency analysis reported in
Section~\ref{subsec:statistical} (mean intra-run $\tau =
0.548$, only 35\% identical rankings for this condition),
suggests a compounding effect: the event-counting
mechanism both produces less reliable scores and
amplifies stochastic output variability in GPT-4o. By
contrast, Claude maintains $\tau = 0.419$ and $\rho =
0.521$ under the same instruction, with higher intra-run
consistency ($\tau = 0.765$), indicating greater
robustness to this particular evaluation format.

An interesting divergence appears between exact match
metrics and rank correlation metrics across models.
Against expert hard vote, Gemini tends to excel at
placing the best debater at the top of the ranking
(highest W-Acc in Instructions 1 and 4), while Claude
produces a more consistent overall ordering across all
positions (highest $\rho$ in Instructions 2 and 3).
GPT-4o, despite its lower rank correlations, achieves
competitive Debaters Accuracy in several conditions,
suggesting it may correctly place individual debaters
in specific positions even when the overall ordering
is less consistent. This complementarity suggests that
the three models may capture different aspects of
debate quality, a hypothesis that warrants further
investigation.

\section{Discussion}
\label{sec:discussion}

This section synthesizes the main findings of the study
in relation to the three research questions
(Section~\ref{subsec:findings}), discusses practical
implications for educational contexts
(Section~\ref{subsec:implications}), and acknowledges
the limitations of the work
(Section~\ref{subsec:limitations}).

\subsection{Main Findings}
\label{subsec:findings}

\textbf{RQ1: How reliable are expert human judgments
when assessing semi-structured academic debates in
Brazilian Portuguese, and what patterns of agreement
and disagreement emerge across evaluation criteria?}

The expert annotations in DEBISS-eval achieved moderate
absolute agreement at the individual judge level
(ICC(2,1) $= 0.454$) and moderate to good  agreement
when averaged across all five raters (ICC(2,k) $=
0.806$, ICC(3,k) $= 0.915$). These values confirm that
while individual judges may diverge on the absolute
scores assigned to a given debater, the mean of five
independent ratings provides a stable and trustworthy
consensus ranking suitable for use as an expert consensus
reference.

Agreement varied substantially across the nine
evaluation criteria. Engagement exhibited the highest
concordance (ICC(2,1) $= 0.476$, Krippendorff's
$\alpha = 0.441$), likely because participation levels
are relatively straightforward to observe: a debater
either responds to others' contributions or does not.
Coherence, by contrast, showed the lowest agreement
(ICC(2,1) $= 0.280$, $\alpha = 0.227$), reflecting the
more interpretive nature of assessing whether a
debater's positions remain logically consistent across
an extended spoken discourse. Persuasion ($\alpha =
0.421$) and Argumentation ($\alpha = 0.376$) fell in
the mid-range, suggesting that while judges broadly
agree on what constitutes effective argumentation, the
precise boundaries between adequate and strong
performance involve genuinely subjective judgments.

These patterns have important implications for the
design of automated assessment systems. Criteria on
which human judges themselves disagree (such as
Coherence) represent inherently harder targets for
automated evaluation, and lower LLM performance on
such dimensions should not be interpreted as a
deficiency of the model alone but rather as a
reflection of the task's intrinsic difficulty. The
qualitative judges' notes further enrich the benchmark
by providing detailed, in-context observations that
capture evaluative reasoning beyond what numerical
scores can convey, as illustrated in
Figure~\ref{fig:judge_notes}.

\textbf{RQ2: To what extent can commercial LLMs
approximate the expert assessments established in
DEBISS-eval, and how do these automated assessments
compare against participants' self-evaluations?}

The results demonstrate that commercial LLMs can
approximate expert human judgments to a meaningful
degree, though with important caveats. Against the
expert consensus rankings (soft vote), the
best-performing configuration (Gemini with Instruction
4) achieved Winners Accuracy of $0.69$ and rank
correlations of $\tau = 0.65$ and $\rho = 0.74$,
indicating that LLMs are capable of identifying the
strongest debaters in a group with moderate reliability.
Against the hard vote reference, the same configuration
achieved W-Acc $= 0.625$, $\tau = 0.581$, and $\rho =
0.670$.

To contextualize these results, participants' own
self-assessments achieved W-Acc $= 0.556$ and $\tau =
0.637$ against the hard vote reference. The best LLM
configuration approaches but does not consistently
exceed this human baseline on rank correlation ($\tau =
0.581$ vs. $0.637$), though it surpasses it on Winners
Accuracy ($0.625$ vs. $0.556$). This suggests that the
best LLM configurations approximate expert judgments at
a level broadly comparable to human self-reflection.

However, Debaters Accuracy remained modest across all
conditions (best D-Acc $= 0.52$ against soft vote,
$0.503$ against hard vote), indicating that while LLMs
can reliably distinguish between strong and weak
performers, they struggle to accurately rank debaters
with similar performance levels. This finding is
consistent with the inherent difficulty of the task:
even among expert human judges, inter-annotator
agreement at the individual level was moderate (ICC(2,1)
$= 0.454$), suggesting that fine-grained ranking
involves genuinely subjective judgments on which even
trained evaluators do not fully agree. That LLMs
approach this level of agreement, rather than
substantially exceeding or falling below it, suggests
that the models are capturing real evaluative signal
rather than merely exploiting surface-level heuristics.

A notable finding is that LLM-generated rankings show
consistently higher alignment with self-assessment
rankings than with expert judge rankings. For instance,
Claude with Instruction 2 achieved W-Acc $= 0.765$ and
$\rho = 0.733$ against self-assessments, compared to
W-Acc $= 0.438$ and $\rho = 0.639$ against expert hard
vote. This asymmetry suggests that LLMs and
self-assessors may share a common evaluative basis
grounded in directly observable discourse features, such
as speaking frequency, responsiveness to questions, and
verbal fluency. The expert judges, by contrast, were
trained linguists who evaluated debaters across nine
criteria, including less immediately observable
dimensions such as coherence, preparation, and mastery
of the topic. The higher LLM alignment with
self-assessments may indicate that current LLMs are
better at capturing surface-level discourse features
than deeper evaluative dimensions that require
specialized expertise to assess. Alternatively, both
LLMs and participants may share certain biases, such as
equating higher participation volume with better
performance, that expert judges are trained to look
beyond.

\textbf{RQ3: How sensitive are LLM assessment outcomes
to variations in instruction design and model selection?}

The sensitivity analysis, supported by non-parametric
statistical tests with FDR correction for multiple
comparisons, revealed that instruction design shows a
more pronounced effect on assessment quality than model
selection in this study. After applying
Benjamini-Hochberg correction across all 36 pairwise
Wilcoxon tests, the only statistically significant
differences involved instruction design: Instruction 3
(event-based) produced significantly worse rankings than
Instruction 4 (rubric-based) on both Kendall's $\tau$
($p_{\text{adj}} = 0.034$, $r = 0.448$) and Spearman's
$\rho$ ($p_{\text{adj}} = 0.034$, $r = 0.464$), both
with medium effect sizes. No pairwise model comparison
survived FDR correction on any metric.

Regarding instruction design, Instruction 4
(rubric-based) achieved the best mean results across all
six metrics ($\tau = 0.515$, $\rho = 0.596$, W-Acc $=
0.542$), while Instruction 3 (event-based) consistently
yielded the weakest performance ($\tau = 0.363$, $\rho =
0.422$). Instructions 1 (unconstrained) and 2
(criteria-aligned) performed comparably in the mid-range,
with no significant differences among Instructions 1, 2,
and 4.

Regarding model selection, no statistically significant
differences were found after correction. The comparison
between Claude and GPT-4o on Spearman's $\rho$ showed a
small effect size ($r = 0.294$) that did not survive
correction ($p_{\text{adj}} = 0.167$). Gemini excelled at
winner identification in certain configurations (W-Acc $=
0.625$ with Instruction 4), Claude exhibited the most
stable performance across instruction variants, and
GPT-4o showed the largest performance variance. This
complementarity, combined with the closed-source nature
of all three models, underscores the importance of
empirical validation for any specific deployment scenario.

The intra-run consistency analysis represents an
additional noteworthy finding. Despite all models being
configured with a temperature of $0.0$, the overall mean
intra-run $\tau$ was $0.83$, with only 61\% of
condition-debate pairs producing identical rankings across
all three runs. Claude exhibited the highest consistency
($\tau = 0.88$), followed by Gemini ($\tau = 0.85$) and
GPT-4o ($\tau = 0.76$). This confirms that commercial LLM
APIs do not guarantee fully deterministic outputs even at
zero temperature, underscoring the importance of the
three-run averaging procedure adopted in this study.

\subsection{Practical Implications}
\label{subsec:implications}

The findings of this study have several practical
implications for the deployment of LLM-based debate
assessment in educational contexts.

First, the expert annotation process documented in
DEBISS-eval demonstrates that reliable expert consensus for
debate assessment can be established through structured
evaluation protocols with multiple independent judges.
The moderate to good agreement achieved (ICC(2,k) $=
0.806$) provides a methodological template for
researchers seeking to create similar benchmarks for
other debate formats, languages, or educational
contexts.

Second, the results suggest that LLMs can serve as
\textit{auxiliary} tools for debate assessment,
particularly for identifying the strongest and weakest
performers in a group. This could be valuable in
large-enrollment courses where individual expert
evaluation of every debate is impractical. However, the
modest Debaters Accuracy values across all conditions
(best D-Acc $= 0.52$) indicate that LLMs should not be
used as the sole basis for fine-grained ranking or
grading decisions without human oversight.

Third, the finding that rubric-based instructions (Instruction 4) significantly outperform event-based approaches (Instruction 3) on both rank correlation metrics (Kendall's $\tau$ and Spearman's $\rho$, $p_{\text{adj}} = 0.034$, medium effect sizes) has direct practical implications: educators deploying LLM-based assessment should provide clear, structured evaluation rubrics rather than relying on event-counting mechanisms. At the same time, the
comparable performance of the unconstrained Instruction
1 on winner identification (mean W-Acc $= 0.479$)
suggests that even simple, unstructured queries can
yield useful preliminary assessments.

Fourth, the higher alignment between LLM assessments
and self-evaluations than between LLM assessments and
expert judgments highlights an important caveat:
LLM-based assessment may systematically differ from
expert evaluation in ways that are not immediately
apparent from aggregate metrics alone. Educators should
be aware that LLMs may overweight certain discourse
features (e.g., participation volume, verbal fluency)
relative to others (e.g., depth of reasoning, coherence
across the full debate).

Finally, the introduction of the DEBISS-eval benchmark
provides a standardized resource for future research on
automated debate assessment in Brazilian Portuguese. The
availability of expert annotations, self-assessments,
and qualitative judge commentaries enables a wide range
of follow-up studies, from fine-grained error analysis
to the development of specialized assessment models.

\subsection{Limitations}
\label{subsec:limitations}

This study has several limitations that should be
considered when interpreting the results.

\textbf{Corpus size.} The DEBISS-eval benchmark
comprises 16 debates with 67 debaters. While this is
sufficient for an initial empirical investigation, the
small sample size limits the statistical power of
comparisons across experimental conditions. Several
Friedman tests approached but did not reach significance
(e.g., Gemini across instructions: $p = 0.069$;
GPT-4o: $p = 0.072$), suggesting that meaningful
differences may exist but cannot be confirmed with the
current sample. Expanding the benchmark with additional
debates would strengthen the generalizability of the
findings.

\textbf{Closed-source models.} All three LLMs evaluated
in this study are commercial, closed-source systems
whose training data, architectures, and fine-tuning
procedures are not publicly disclosed. This has two
consequences: first, the observed performance
differences cannot be attributed to specific
architectural or training choices; second, the results
are not fully reproducible, as model behavior may change
with provider updates. Future work should evaluate
open-source models to address both concerns.

\textbf{Instruction design scope.} The four instruction
variants tested represent a limited sample of the
possible design space. All instructions employed a
zero-shot configuration without techniques such as
chain-of-thought prompting, few-shot examples, or
multi-turn deliberation. While this reflects a realistic
scenario in which educators interact with LLMs without
specialized prompt engineering expertise, more
sophisticated approaches may yield substantially
different results.

\textbf{Ranking-only evaluation.} The primary evaluation
framework is based on ranking comparisons, which capture
the relative ordering of debaters but not the absolute
quality of their performances. As noted in the
educational assessment literature, absolute scoring can
be at least as important as relative ranking, as it
provides individual-level feedback rather than
comparative positioning. Future work should incorporate
absolute score comparisons.

\textbf{Single topic and language.} All debates address
the same theme (``Generative Artificial Intelligence and
its Impacts on Society'') and are conducted in Brazilian
Portuguese. The extent to which findings generalize to
other debate topics, disciplinary contexts, or languages
is an open question.

\textbf{Output variability.} Although all experiments
were conducted with a temperature of $0.0$ and each
condition was repeated three times with results
averaged, intra-run consistency analysis revealed that
commercial LLM APIs do not produce fully deterministic
outputs even at zero temperature (mean intra-run $\tau =
0.83$, with only 61\% of conditions producing identical
rankings across all three runs). While the averaging
procedure mitigates this variability, future work could
explore higher temperature settings combined with
self-consistency techniques to potentially improve
reliability.

\textbf{Cross-lingual evaluation.} The evaluation
instructions were provided in English while the debate
transcriptions are in Brazilian Portuguese. Whether
providing instructions in Portuguese would affect
assessment quality is an empirical question that was not
investigated in this study.

\section{Conclusion}
\label{sec:conclusion}

This paper presented two contributions to the automated
assessment of academic debates in Brazilian Portuguese.
First, we introduced DEBISS-eval, an expert-annotated
benchmark built upon the DEBISS corpus of 16
semi-structured classroom debates, extended with quality
assessments from five independent judges across nine
evaluation criteria, achieving moderate to good
inter-annotator agreement (ICC(2,k) $= 0.806$, ICC(3,k)
$= 0.915$). To the best of our knowledge, DEBISS-eval is
the first publicly available benchmark specifically
designed for automated assessment of semi-structured
debates in Brazilian Portuguese. Second, we conducted an
empirical study evaluating three commercial LLMs (GPT-4o,
Gemini 2.5 Flash, and Claude Opus) on their ability to
approximate both expert judgments and participants'
self-assessments, examining the sensitivity of
assessments to variations in instruction design across
four evaluation configurations.

The results indicate that LLMs can approximate expert
human judgments to a meaningful degree, with the best configurations achieving Winners Accuracy of 0.69 and rank correlations up to
ρ = 0.74 against expert consensus rankings (soft
vote). Compared with participants' own self-assessments, the best LLM configurations surpassed this human baseline in winner identification (W-Acc = 0.625 vs.\ 0.556, hard vote) while approaching but not exceeding it in rank correlation ($\tau = 0.581$ vs.\ $0.637$), suggesting that LLMs hold potential as auxiliary tools for debate assessment in educational contexts. However, fine-grained ranking remains challenging, with the best D-Acc reaching 0.52 against the soft-vote reference and 0.503 against the hard-vote reference. The sensitivity analysis further indicated that instruction design had a more pronounced effect on assessment quality than model selection: the contrast between event-based and rubric-based instructions yielded the only statistically significant differences after correction for multiple comparisons, whereas no pairwise model comparison reached significance.

Several directions for future work emerge from this
study. First, expanding the DEBISS-eval benchmark with
additional debates covering diverse topics and participant
populations would strengthen the generalizability of the
findings. Second, evaluating open-source LLMs would
address the reproducibility limitations inherent to
closed-source models and enable deeper analysis of model
behavior. Third, incorporating more sophisticated
evaluation protocols, such as chain-of-thought prompting,
multi-turn deliberation, or multi-agent approaches, could
improve assessment quality beyond the zero-shot
configurations tested here. Fourth, extending the
evaluation framework to include absolute score comparisons
and qualitative analysis of LLM-generated justifications
would provide a more complete understanding of what LLMs
capture and miss when assessing debate quality. Finally,
investigating potential biases in LLM assessments,
including sensitivity to sociolinguistic variation in
Brazilian Portuguese, represents an important direction
for ensuring fairness in educational applications.

\section*{Declarations}

\subsection*{Authors' Contributions}

KDFS: Conceptualization, Methodology, Investigation,
Formal Analysis, Data Curation, Software, Writing
(Original Draft), and Visualization. CECC:
Conceptualization, Methodology, Supervision, Writing
(Review and Editing), and Project Administration. All
authors read and approved the final manuscript.

\subsection*{Competing Interests}

The authors declare that they have no competing interests.

\subsection*{Funding}
This study was financed in part by the Coordenação de Aperfeiçoamento de Pessoal de Nível Superior -- Brasil (CAPES) -- Finance Code 001, through a master's scholarship granted to the first author.

\subsection*{Acknowledgements}

The authors would like to thank the Federal University
of Campina Grande (UFCG) for providing academic and
institutional support throughout the development of this
research. We are also grateful to the five expert judges
who volunteered their time and expertise to evaluate the
debates in the DEBISS-eval benchmark. Additionally,
the authors thank the 67 undergraduate students who
participated in the debates and consented to the use of
their data for research purposes.


\subsection*{Availability of Data and Materials}

In the interest of reproducibility and open science, all
data, analysis scripts, and supplementary materials used
in this study are publicly available. This includes the
complete DEBISS-eval benchmark (debate transcriptions,
expert annotations, self-assessment data, and evaluation
guidelines), the instruction prompts used for the LLMs,
and the code required to replicate the experiments and
analyses presented in this paper. The resources can be
accessed at the following GitHub repository:
\url{https://github.com/AINDA-Project-UFCG/DEBISS-Eval}.

\subsection*{Disclosure Statement}

The authors used ChatGPT and Claude solely to assist with
grammatical review and language polishing of portions of 
the manuscript. All content, ideas, analyses, and 
interpretations were produced by the authors, and all 
AI-assisted revisions were reviewed, validated, and 
approved by the authors. The LLMs evaluated in this 
study (GPT-4o, Gemini 2.5 Flash, and Claude Opus) were accessed
through their respective commercial APIs, and the
associated costs were borne by the authors.

\appendix


\section{Evaluation Instructions}
\label{app:prompts}

This appendix presents the complete text of the four
evaluation instructions used in the experiments. All
instructions were provided in English, while debate
transcriptions remained in Brazilian Portuguese.

\subsection{Instruction 1 (Unconstrained)}
\label{app:prompt1}

\begin{lstlisting}[basicstyle=\ttfamily\scriptsize,
breaklines=true,frame=single]
Adopt the persona of a meticulous, critical and
detailed debate judge. Your goal is to be exhaustive
in your analysis.

You are tasked to analyze the performance of debaters
in a debate. The input is a text containing the
instructions and the speeches of debaters and the
moderator (labeled DEBATE, in brazilian portuguese),
who proposes the dynamics of the debate. Each speech
is associated with a speaker, indicated by their label
written in uppercase (e.g., "- DEBATER 1: Hi, how are
you?" or "-MODERATOR: "Good"). It's important to note
that the moderator also plays a crucial role in the
debate by proposing questions that are subsequently
answered by the debaters. The theme of the debate is
"Generative AI and its impacts on society." Your goal
is to analyze and evaluate the debaters based on their
performance and assign an overall score. The response
should include both the evaluation of debaters (written
in english) and the overall scoring based on the
evaluation criteria.

IMPORTANT: Please provide all response content in
english.

OUTPUT:
The output is a .json format file, following the
example below:

{
  "evaluation_criteria": "...",
  "debaters": [
    {
      "name": "Debater 1",
      "overall_score": 8.5,
      "performance_evaluation": "..."
    },
    {
      "name": "Debater 2",
      "overall_score": 9.9,
      "performance_evaluation": "..."
    }
  ]
}

DEBATE:
\end{lstlisting}

\subsection{Instruction 2 (Criteria-Aligned)}
\label{app:prompt2}

\begin{lstlisting}[basicstyle=\ttfamily\scriptsize,
breaklines=true,frame=single]
Adopt the persona of a meticulous, critical and
detailed debate judge. Your goal is to be exhaustive
in your analysis.

You are tasked to analyze the performance of debaters
in a DEBATE. The speeches are in Brazilian Portuguese.
The input is a text containing the instructions and
the speeches of debaters and the moderator, who
proposes the dynamics of the debate. Each speech is
associated with a speaker, indicated by their label
written in uppercase (e.g., "-MODERATOR: "Seja
bem-vindo ao debate." or "-DEBATER 1: Obrigado!").
It's important to note that the moderator also plays
a crucial role in the debate by proposing questions
that are subsequently answered by the debaters. The
theme of the debate is "Generative AI and its impacts
on society." Your goal is to analyze and evaluate the
debater's performance. The response should include
each debater's Overall Score both the analysis of
debaters and the Evaluation Criteria adopted,
including the overall scoring.

IMPORTANT: Please provide all response content in
english.

Instructions:

Analyze the provided text, which contains the speeches
of debaters and the moderator;
Evaluate the performances of debaters based on the
Evaluation Criteria section, but also based on their
speeches, and considering their responses to the
moderator's questions. The performances analysis must
be written in english;
Assign an individual overall score (in a 0-10 scale)
to each debater, for each evaluation criteria provided.

Evaluation Criteria:

1. Organization and Clarity
2. Use of Examples
3. Argumentation
4. Coherence
5. Persuasion
6. Engagement
7. Adaptability
8. Preparation
9. Mastery of the Topic

Provide an overall performance analysis for each
debater.

IMPORTANT: Please provide all response content in
english. It is equally important to identify negative
instances as it is to identify positive ones.

OUTPUT:

All text provided in the response must be in english.
The output is a .json format file, written in english,
following the example below:

{
  "debaters": [
    {
      "name": "Debater 1",
      "overall_score": 8.5,
      "scores": {
        "organization_and_clarity": 8.0,
        "use_of_examples": 8.5,
        "argumentation": ...,
        "coherence": ...,
        "persuasion": ...,
        "engagement": ...,
        "adaptability": ...,
        "preparation": ...,
        "mastery_of_the_topic": ...
      },
      "performance": {
        "performance_analysis": "..."
      }
    }
  ]
}

DEBATE:
\end{lstlisting}

\subsection{Instruction 3 (Event-Based)}
\label{app:prompt3}

\begin{lstlisting}[basicstyle=\ttfamily\scriptsize,
breaklines=true,frame=single]
Adopt the persona of a meticulous, critical and
detailed debate judge. Your goal is to be exhaustive
in your analysis.

IMPORTANT: Please provide all response content in
english. It is equally important to identify negative
instances as it is to identify positive ones.

Output:

The output is a .json format file, following the
example below. Please note that the keys in the json
should be in snake_case.

{
  "debaters": [
    {
      "name": "Debater 1",
      "positive_events": {
        "good_organization_and_clarity": [
          "Presented a very clear opening statement",
          "..."
        ],
        "effective_use_of_examples": ["..."],
        "strong_argumentation": ["..."],
        "high_coherence": ["..."],
        "effective_persuasion": ["..."],
        "active_engagement": ["..."],
        "good_adaptability": ["..."],
        "evidence_of_preparation": ["..."],
        "strong_mastery_of_topic": ["..."]
      },
      "negative_events": {
        "poor_organization_and_clarity": ["..."],
        "ineffective_use_of_examples": ["..."],
        "weak_argumentation": ["..."],
        "low_coherence": ["..."],
        "ineffective_persuasion": ["..."],
        "lack_of_engagement": ["..."],
        "poor_adaptability": ["..."],
        "lack_of_preparation": ["..."],
        "weak_mastery_of_topic": ["..."]
      },
      "performance": {
        "performance_analysis": "..."
      }
    }
  ]
}

DEBATE:
\end{lstlisting}

\subsection{Instruction 4 (Rubric-Based)}
\label{app:prompt4}

\begin{lstlisting}[basicstyle=\ttfamily\scriptsize,
breaklines=true,frame=single]
Adopt the persona of a meticulous, critical and
detailed debate judge. Your goal is to be exhaustive
in your analysis.

IMPORTANT: Please provide all response content in
english. It is equally important to identify negative
instances as it is to identify positive ones.

Output:

The output is a .json format file, the following
example shows the structure to be followed by the
response. Please note that keys must be in snake_case.

{
  "debaters": [
    {
      "name": "Debater 1",
      "evaluation_aspects": {
        "organization_and_clarity": {
          "score": 5,
          "occurrences": [
            "Presented a very clear opening
             statement (+3)",
            "Structure of the final argument was
             a bit confusing (-1)",
            "Answer to the second question was
             well-organized (+3)"
          ]
        },
        "use_of_examples": {
          "score": 4,
          "occurrences": ["..."]
        },
        "argumentation_quality": {
          "score": ...,
          "occurrences": ["..."]
        },
        "coherence": {
          "score": ...,
          "occurrences": ["..."]
        },
        "persuasion": {
          "score": ...,
          "occurrences": ["..."]
        },
        "engagement": {
          "score": ...,
          "occurrences": ["..."]
        },
        "adaptability": {
          "score": ...,
          "occurrences": ["..."]
        },
        "preparation": {
          "score": ...,
          "occurrences": ["..."]
        },
        "mastery_of_the_topic": {
          "score": ...,
          "occurrences": ["..."]
        }
      },
      "performance": {
        "performance_analysis": "..."
      }
    }
  ]
}

DEBATE:
\end{lstlisting}


\section{Expert Evaluation Guidelines}
\label{app:guidelines}

This appendix presents the evaluation guidelines
provided to the five expert judges. The original
guidelines were administered in Brazilian Portuguese
via a structured online form. The evaluation form
contained the following sections:

\subsection{General Instructions}

\begin{quote}
\scriptsize
For each debate, judges were asked to:

\begin{enumerate}
\item Listen to the complete audio recording and read
the corresponding transcription.
\item Provide a general impression of the debate as a
whole, describing the overall quality and dynamics of
the discussion.
\item Evaluate each debater individually on nine
criteria using a five-point scale.
\item For each debater, write a detailed account of
specific moments or behaviors that stood out during
their performance.
\item Indicate which debater they considered to have
delivered the best overall performance, with a written
justification.
\end{enumerate}
\end{quote}

\subsection{Form Structure}

The evaluation form was structured as follows:

{\scriptsize
\begin{enumerate}
\item \textbf{Debate identification:} Debate number.

\item \textbf{General impression:} Open-ended field
for overall comments about the debate.

\item \textbf{Per-debater evaluation (Debaters 1, 2,
and 3):} For each debater, the form included:
\begin{itemize}
\item Nine criteria rated on a five-point ordinal
scale (Very poor, Poor, Fair, Good, Very good).
\item An open-ended field for detailed qualitative
observations.
\end{itemize}

\item \textbf{Conditional evaluation (Debaters 4 and
5):} A binary question (``Was there a Debater 4/5?'')
preceded the evaluation fields for the fourth and
fifth debaters. If the answer was ``No,'' the
remaining fields for that debater were skipped.

\item \textbf{Best debater selection:} A field
indicating which debater delivered the best
performance, followed by an open-ended justification.
\end{enumerate}
}

\subsection{Evaluation Criteria}

{\scriptsize
The nine criteria, each rated on the five-point scale,
were presented to judges as follows:

\begin{enumerate}
\item \textbf{Organization and Clarity:} Logical
progression of ideas, use of transitions, and overall
intelligibility.

\item \textbf{Use of Examples:} Ability to support
arguments with relevant examples from personal
experience, technical knowledge, or external sources.

\item \textbf{Argumentation:} Clarity, logical
structure, and soundness of the arguments presented.

\item \textbf{Coherence:} Internal consistency of
positions throughout the debate.

\item \textbf{Persuasion:} Effectiveness in convincing
others through rhetorical strategies and evidence.

\item \textbf{Engagement:} Level of active
participation, including responding to questions and
commenting on others' contributions.

\item \textbf{Adaptability:} Capacity to respond to
unexpected arguments or shifts in discussion.

\item \textbf{Preparation:} Level of prior preparation
evident in contributions.

\item \textbf{Mastery of the Topic:} Demonstrated
depth of knowledge regarding the subject matter.
\end{enumerate}
}

\bibliographystyle{apalike-sol}
\bibliography{refs}

\end{document}